\documentclass[11pt,a4paper]{article}
\usepackage[T1]{fontenc}
\usepackage[utf8]{inputenc}
\usepackage{tgtermes}
\usepackage[scale=0.92]{tgheros}
\usepackage[margin=23mm,top=24mm,bottom=24mm,headheight=14pt,headsep=13pt,footskip=26pt]{geometry}
\usepackage{amsmath,amssymb,graphicx,booktabs,tabularx,enumitem,caption}
\usepackage{xcolor,fancyhdr,titlesec,placeins}
\usepackage[unicode,colorlinks,bookmarksnumbered]{hyperref}
\usepackage{bookmark}
\newcommand{\paperTitle}{AutoStriking: Agile and Autonomous Robot Tennis with Onboard Perception}
\title{\paperTitle}
\author{Pengfei Guo, He Kong}
\date{}
\definecolor{ink}{HTML}{172C3A}
\definecolor{cite}{HTML}{116963}
\definecolor{blue}{HTML}{235074}
\hypersetup{linkcolor=blue,citecolor=cite,urlcolor=blue,
  pdftitle={\paperTitle},pdfauthor={Pengfei Guo, He Kong}}
\setlist[enumerate]{leftmargin=1.8em,itemsep=2pt,topsep=4pt,parsep=0pt}
\AtBeginEnvironment{thebibliography}{\interlinepenalty=10000}
\titleformat{\section}{\sffamily\bfseries\Large\color{ink}}{\thesection}{.75em}{}
\titleformat{\subsection}{\sffamily\bfseries\large\color{ink}}{\thesubsection}{.75em}{}
\titlespacing*{\section}{0pt}{14pt plus 3pt minus 2pt}{6pt}
\titlespacing*{\subsection}{0pt}{11pt plus 2pt minus 2pt}{4pt}
\newcommand{\paperhead}{AutoStriking}
\newcommand{\startappendix}{%
  \clearpage\appendix
  \titleformat{\section}{\sffamily\bfseries\large\color{ink}}{Appendix~\thesection}{.75em}{}
  \setcounter{figure}{0}
  \renewcommand{\thefigure}{\Alph{section}\arabic{figure}}
  \renewcommand{\theHfigure}{app.\Alph{section}.\arabic{figure}}}
\begin{document}
\thispagestyle{plain}
\begingroup
\centering
{\sffamily\bfseries\fontsize{20}{24}\selectfont\color{ink}\paperTitle\par}
\vspace{5pt}{\large Pengfei Guo\textsuperscript{1,\textdagger}\qquad He Kong\textsuperscript{2,1,*}\par}
\vspace{2pt}{\small \textsuperscript{1}Xingchen Embodied AI\quad \textsuperscript{2}Southern University of Science and Technology\par}
\vspace{1pt}{\footnotesize \textsuperscript{\textdagger}\,First author and project lead\qquad \textsuperscript{*}\,Corresponding author\par}
\vspace{6pt}
{\color{ink}\hrule height .65pt}
\endgroup
\vspace{9pt}
\pdfbookmark[1]{Abstract}{abstract}
\begingroup\small
\setlength{\leftskip}{1em}\setlength{\rightskip}{1em}
\noindent{\sffamily\bfseries\color{ink}Abstract}\quad A robot playing tennis must judge incoming shots while moving, even as its motion changes what it can observe and which strokes remain feasible on the next shot. We present AutoStriking, a legged manipulation system that learns to sustain rallies without a prescribed stroke for each shot. Two task rewards evaluate the swing and the outgoing ball. A generalized impact time lets us score alignment and normal closing speed for both hits and near misses. On contact, we compute a generalized return trajectory to score clearance and landing position even when the net stops the ball. We train a detection encoder jointly for trajectory prediction and whole-body control. At execution time we remove the prediction head. The policy generates whole-body actions directly from shared features of the detection history and the robot's own state. In closed-loop simulation with modeled onboard sensing, a virtual opponent selects baseline shots predicted to be reachable from the robot's position. In the main experiment, two independently trained policies returned 80.0\% and 86.8\% of incoming shots in bounds. With the same budget of 10,000 iterations, removing trajectory supervision reduced these rates to 19.3\% and 33.1\%. The full policies achieved 89 pairs of consecutive in-bounds returns with at least 2 m of net horizontal base displacement on each stroke.\par
\endgroup

\begin{figure}[!htbp]
\centering
\includegraphics[width=\linewidth]{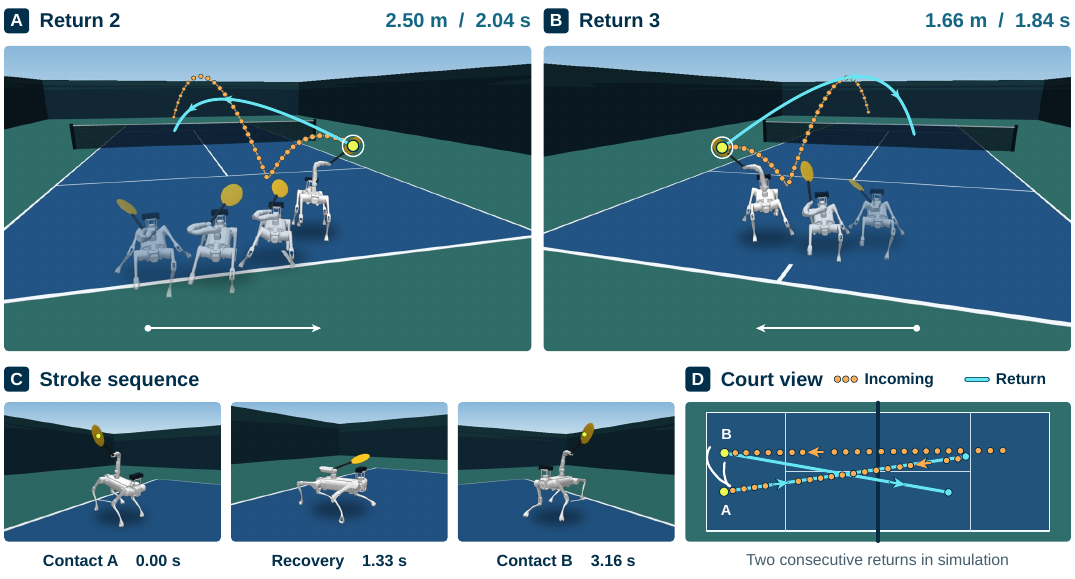}
\caption{\textbf{A legged manipulator makes two consecutive returns on the move.} A and B show the robot's second and third returns in one rally. From the opponent's stroke to contact, net horizontal base displacement was 2.50 m in 2.04 s in A and 1.66 m in 1.84 s in B. Both returns landed in bounds. Orange dots trace the incoming ball, solid teal lines trace the return, and white arrows indicate base motion. C shows recovery and the next contact, with time zero at contact in A. D shows the court from above, with the base trajectory in white. The return in A nearly retraces the incoming path in the horizontal plane, so the orange and teal traces overlap. This separate simulation with training seed 43 is excluded from the evaluation in Section~\ref{sec:5}.}\label{fig:1}
\end{figure}

\section{Introduction}\label{sec:1}

After a return near the sideline, a tennis player may still be moving outward or already turning back. The same incoming trajectory then leaves different options for the next stroke. The return also affects when and where the opponent can reply and thus the time available to prepare. We study how a legged manipulator can sustain rallies autonomously while covering large distances using only onboard perception (Figure~\ref{fig:1}). Locomotion changes the arm mount's position and velocity, affecting racket reach and impact velocity. Reaction forces from the swing in turn affect base motion. Each stroke sets the initial state for the next, a coupling lost when the robot is reset between shots.

Onboard perception also couples observation and action. As the robot responds to observations, its motion changes the ball's image position and velocity, affecting the reliability of subsequent measurements. Waiting a few frames may improve anticipation but leaves less time to move. If an early prediction proves wrong, the speed already gained makes it harder to reverse direction. Both ball and robot move while a new observation is in transit, so a previously feasible action may no longer be possible.

Ma et al. \cite{ref1} demonstrated cooperative badminton rallies between a human and a legged manipulator using only onboard sensing. The robot adjusts its posture as it runs and swings to keep the shuttlecock in view longer. The system updates the interception target from the estimated flight path and sets swing height, speed, and orientation by rule. A whole-body policy tracks these targets. Yet the same trajectory can offer different opportunities to a robot that is accelerating and one that is changing direction. Given an uncertain trajectory and limited reaction time, can the robot use onboard observations to coordinate footwork and swing and repeatedly return the ball in bounds without explicit commands for each stroke?

Prescribing a stroke gives the policy a clear training target. Even on a miss, the racket's deviation from the target can be measured at the prescribed time. But different combinations of footwork and swing timing can produce valid returns against the same shot. A fixed reference may penalize equally effective alternatives. Rewarding contact alone poses a different problem. Swinging into the ball and retreating with it can earn the same score while producing very different returns.

In legged locomotion, rewarding forward progress or energy efficiency can lead to obstacle negotiation or the emergence of distinct gaits \cite{ref2,ref3}. We likewise want coordinated footwork and swings to emerge as the robot learns to return the ball. Early in training, successful returns are rare. A binary reward gives no credit for reducing a miss from half a meter to a few centimeters. Hindsight experience replay (HER) \cite{ref4} makes failed attempts useful in multi-goal reinforcement learning by relabeling goals with states the agent reached. In tennis, we want to keep the original goal and measure how close each attempt came to achieving it.

Two failure modes complicate this evaluation. A missed swing has no instant of contact at which to measure the error. When the net stops a return, we cannot observe where the ball would have landed. We extend the racket face to a moving plane. The instant the ball's surface reaches the plane gives us a common event for evaluating hits and near misses. For actual hits, we follow PACE \cite{ref5} in evaluating the return at contact. We propagate the outgoing ball state without net obstruction to estimate where even a blocked return would have landed.

The robot often has to decide how to move well before it swings. A sequence of stereo observations and a few intermittent monocular detections may yield similar trajectory estimates, yet acting immediately on the two estimates can carry different risks. Passing only the trajectory to the controller could discard this distinction. Inspired by how UniAD \cite{ref6} organizes perception and prediction around the final task, we supervise the detection encoder with future ball trajectories and use task returns to shape the information it retains for control. We make three contributions in AutoStriking.

\begin{enumerate}
\item \textbf{Swing evaluation at a generalized impact time.} We detect when the signed gap between the ball's surface and the moving racket plane crosses zero. At the first crossing that qualifies as contact or a near miss, we jointly evaluate alignment and normal closing speed. Combining this score with immediate feedback from a generalized return trajectory lets the policy learn from misses and blocked returns without a prescribed contact point or time.
\item \textbf{A perceptual representation for whole-body control.} We train a shared encoder for incoming trajectory prediction and control. At execution time, the policy maps features of the detection history and the robot state to joint targets without first producing an explicit trajectory forecast.
\item \textbf{System integration and closed-loop evaluation in simulation.} We integrate two stereo rigs with different optics into a legged manipulator's whole-body control loop and evaluate rallies in simulation, preserving ball trajectories and robot states across strokes.
\end{enumerate}

The virtual opponent plays its next shot from the robot's actual return trajectory and selects baseline shots predicted to be reachable from the robot's position. Across 28,768 incoming shots, two independently trained policies achieved in-bounds rates of 80.0\% and 86.8\%. The opponent played 1,595 follow-up shots after in-bounds returns with at least 2 m of net horizontal base displacement. The two policies returned 80.2\% and 88.0\% of these follow-up shots in bounds. In 83 rallies, the robot returned two consecutive shots in bounds with at least 2 m of net horizontal base displacement on each stroke.

\section{Related Work}\label{sec:2}

\subsection{Dynamic Loco-Manipulation and Whole-Body Control}\label{sec:2.1}

A legged manipulator can extend the arm's workspace by moving its base while maintaining balance during manipulation. One approach to this coupling supplies the arm's dynamic plan to a learned locomotion controller so it can account for disturbances from manipulation when stepping \cite{ref7}. Another approach uses a single policy to generate leg and arm actions jointly. Deep Whole-Body Control \cite{ref8} tracks base velocity and end-effector pose with a unified policy. In UMI-on-Legs \cite{ref9}, a manipulation policy specifies an end-effector trajectory, and a whole-body controller coordinates the legs and arm to realize it. Both systems coordinate whole-body motion given a command specifying the desired end-effector motion.

Dynamic tasks such as throwing admit many whole-body motions that achieve the same goal. Fey et al. \cite{ref10} use reference trajectories to guide initial exploration and then refine the motion using task outcomes such as throwing distance. Soccer robots must also adapt their footwork and contact actions continuously to a moving ball \cite{ref11,ref12}. Racket sports combine these demands. Where a player moves determines whether the racket can reach the ball with a suitable orientation and velocity. This raises a question beyond leg–arm coordination. Which part of the system determines the racket motion in response to the incoming ball?

\subsection{Robotic Racket Sports}\label{sec:2.2}

Table tennis, badminton, and tennis all require a robot to intercept an incoming projectile under time pressure and control its outgoing flight through brief contact. Robotic table tennis arms can sustain rallies with humans and use different return strategies in competition \cite{ref13,ref14}. Wheeled tennis robots extend striking to courts that require substantial travel \cite{ref15}. For legged platforms, we distinguish how the robot senses the incoming ball from how it determines the stroke (Table~\ref{tab:1}).

\textbf{Sensing and localization.} External motion capture can supply both ball position and robot pose. HITTER \cite{ref16} uses this information to plan interceptions in table tennis. With onboard vision, the robot's locomotion and swing also move the camera. Ma et al. \cite{ref1} incorporate shuttlecock visibility into whole-body control during badminton rallies. CyboRacket \cite{ref17} updates tennis interception plans using head-mounted RGB-D observations. In its onboard mode, SMASH \cite{ref18} detects the table tennis ball with stereo vision and uses markers on the table for localization. Comparing onboard systems therefore requires specifying how they observe the ball and how they localize the robot.

\textbf{Stroke generation.} Human motion data can provide a prior for whole-body motion. LATENT \cite{ref19} learns a compositional motion space. AdaPT \cite{ref20} adapts motion planning to tracking capabilities to preserve the style of professional tennis strokes. ATHLETE \cite{ref21} combines running and swinging clips into training references. Motion priors can coexist with explicit interception planning. POINT \cite{ref22} estimates motion from an external LiDAR and proprioception, then chooses when to strike based on the predicted execution outcomes of alternative interception plans.

A striking target can guide training or serve as a command at execution time. PACE \cite{ref5} removes its prediction-based approach reward late in the incoming flight, while the deployed policy still receives the predicted apex after the bounce and a torso displacement command. In the prediction-free variant of Liu et al. \cite{ref23}, the policy generates actions directly from past ball positions, yet training still scores the racket pose at a specified impact time.

\textbf{Evaluating swings without a prescribed impact time.} For missed swings, Büchler et al. \cite{ref24} score the minimum distance between the ball and a reference point on the racket. FreeStrike \cite{ref25} records the closest approach of the shuttlecock to the sweet spot as it descends through a specified height interval and awards the proximity reward once. We also seek feedback from misses. We score the swing when the ball's surface first reaches the moving racket plane in a hit or a qualifying near miss. Racket orientation affects when this event occurs. At that instant, we evaluate both spatial error and normal closing speed.

\textbf{Evaluating returns after contact.} At contact, PACE \cite{ref5} predicts where the ball will land and how high it will be at the net. The paper discusses returns that clear the net. In the public implementation, the landing prediction ignores obstruction by the net, and the landing reward does not require predicted clearance. We adopt this principle and score the first landing position along the generalized return trajectory relative to a target region. In contrast, AdaPT's rally configuration \cite{ref20} assigns zero landing reward when the predicted return fails the clearance criterion. ATHLETE \cite{ref21} also evaluates landing positions on predicted trajectories that clear the net.

\begin{table}[!htbp]
\centering
\caption{\textbf{Sensing and motion decisions in representative racket sport systems.} Execution inputs cover only the incoming ball and motion targets. The last column summarizes the main training signals that guide motion. The first eight rows describe physical systems or hardware configurations reported in the papers. The last row describes our closed-loop simulation. Sports, shot distributions, and evaluation protocols differ across studies.}\label{tab:1}
\small\setlength{\tabcolsep}{3pt}\renewcommand{\arraystretch}{1.18}
\begin{tabularx}{\linewidth}{@{}>{\hsize=0.8\hsize\linewidth=\hsize\raggedright\arraybackslash}X>{\hsize=0.74\hsize\linewidth=\hsize\raggedright\arraybackslash}X>{\hsize=0.98\hsize\linewidth=\hsize\raggedright\arraybackslash}X>{\hsize=1.15\hsize\linewidth=\hsize\raggedright\arraybackslash}X>{\hsize=1.33\hsize\linewidth=\hsize\raggedright\arraybackslash}X@{}}
\toprule
{\bfseries System} & {\bfseries Platform and sport} & {\bfseries Sensing and localization} & {\bfseries Key policy inputs at execution} & {\bfseries Motion guidance in training} \\
\midrule
Ma et al. \cite{ref1} & Legged manipulator, badminton & Onboard stereo and localization & Updated interception and swing targets & Whole-body swing tracking and visibility \\
\addlinespace[1.6pt]
CyboRacket \cite{ref17} & Humanoid, tennis & Onboard RGB-D in the base frame & Planned locomotion and wrist commands & Pretrained whole-body tracking policy \\
\addlinespace[1.6pt]
SMASH \cite{ref18}\newline onboard mode & Humanoid, table tennis & Onboard stereo, table AprilTags & Impact position, velocity, and time remaining & Human motion tracking and task rewards \\
\addlinespace[1.6pt]
LATENT \cite{ref19} & Humanoid, tennis & External motion capture & Ball and robot states & Human motion prior and return objective \\
\addlinespace[1.6pt]
POINT \cite{ref22} & Humanoid, tennis & External LiDAR and proprioception & Plan with contact time, location, and stance & Motion prior and interception tracking \\
\addlinespace[1.6pt]
PACE \cite{ref5} & Humanoid, table tennis & External motion capture & Predicted apex and torso displacement command & Approach reward removed late, landing and clearance scored at contact \\
\addlinespace[1.6pt]
Liu et al. \cite{ref23}\newline prediction-free & Humanoid, badminton & External motion capture & Current and five previous ball positions & Racket pose and velocity at a specified time \\
\addlinespace[1.6pt]
FreeStrike \cite{ref25} & Humanoid, badminton & External motion capture & Ball position history and robot state & Closest approach during descent and outgoing flight \\
\addlinespace[1.6pt]
AutoStriking & Legged manipulator, tennis & Simulated onboard detections and localization drift & Detection history features and robot state & Generalized impact time and return trajectory, with footwork guidance \\
\bottomrule
\end{tabularx}
\end{table}

We study sustained autonomous rallies using only onboard perception. Ma et al. \cite{ref1} update targets for the controller to track. Our policy decides how to approach the ball and swing the racket jointly. Compared with systems that learn stroke timing under motion capture \cite{ref23,ref25}, our robot also has to cope with changes in field of view and localization errors induced by its own motion.

\subsection{Representation Learning and Auxiliary Prediction for Visuomotor Control}\label{sec:2.3}

What information does a controller need to recover from an observation history? In legged locomotion, different combinations of friction and payload can produce similar motions. RMA \cite{ref26} first trains an environment encoder jointly with a control policy through reinforcement learning. It then trains an adaptation module to estimate this encoding from recent states and actions. In the authors' simulation comparison, estimating the learned encoding yielded a higher locomotion success rate than directly identifying individual physical parameters.

Onboard vision also has to contend with variations in observation quality. Miki et al. \cite{ref27} combine terrain measurements with proprioceptive history so a quadruped can keep walking when exteroception degrades. Systems with egocentric depth cameras can learn motion cues for obstacle traversal directly from onboard vision \cite{ref28,ref29}. In mobile striking, both the ball and the camera move. Relating measurements across viewpoints requires the camera pose at exposure and the measurement time.

Physical supervision of a perceptual representation leaves open how information reaches the policy. DreamWaQ \cite{ref30} and PIM \cite{ref31} provide both an explicit base velocity estimate and a latent representation at execution time. UniAD \cite{ref6} passes information between modules through queries and uses predicted occupancy to constrain planned trajectories. Another option is to use prediction only during training. Fast-WAM \cite{ref32} separately tests the effects of joint training with video prediction and generating future video at execution time. The policy still benefits from joint training when it omits video generation at inference.

Ball flight provides a physical target for supervision. We ask whether prediction can serve this role during training while the deployed policy acts directly on features of the detection history. In AutoStriking, the trajectory loss and policy gradients update the same detection encoder. Neither the predicted trajectory nor its variance enters the action network.

\section{Problem Formulation}\label{sec:3}

\subsection{Tennis Rallying}\label{sec:3.1}

We study autonomous tennis rallying. Each point begins with an \textbf{opening shot} from the opponent. The robot aims to make successive valid returns within the same rally. It may strike the ball before the second bounce. A return counts as valid if it crosses the net legally and first lands inside the opponent's singles court. The opponent selects a feasible location along the subsequent trajectory to strike again. The point ends when the robot fails to make a valid return or the opponent cannot continue. We call each subsequent shot the opponent actually plays in the same point a \textbf{follow-up shot}.

Between strokes, the robot's pose, velocity, and joint states evolve continuously under the dynamics, and the policy carries its internal state across strokes. The speed and direction of the last return affect where and when the opponent can strike again. Each action therefore changes both the state from which the robot will receive the next shot and the conditions of the next interaction.

\subsection{Whole-Body Control under Partial Observability}\label{sec:3.2}

We measure time in control steps. Let $x_t$ denote the robot's whole-body state at step $t$, and let $s_b(t)$ comprise the ball's position, velocity, and angular velocity. The two stereo rigs capture synchronized images at $\tau_i$, producing a merged frame of candidate detections $z_i$. Let $\tau_i^{\mathrm{lat}}$ denote the delay from exposure until the frame enters the policy's observation window. The conditional observation distribution and the visual history available at step $t$ are

\begin{equation}
z_i\sim\mathcal O(\cdot\mid s_b(\tau_i),x_{\tau_i}),\qquad
H_t=\operatorname{Last}_{K}\!\left((z_i,\tau_i,\tau_i^{\mathrm{lat}})_{\tau_i+\tau_i^{\mathrm{lat}}\leq t}\right).
\end{equation}

Here, $\operatorname{Last}_{K}$ retains the latest $K$ frames in arrival order. A frame $z_i$ may contain false positives or be empty. Base motion changes the ball's range, bearing, and image velocity relative to the camera, affecting observation accuracy and availability. Actions also change the position and velocity of the arm's mounting point, altering which racket motions remain feasible in the time available. The same whole-body state $x_t$ links these two processes.

Let $u_t$ collect the available proprioceptive measurements, racket state, and base pose estimate. The policy $\pi$ selects action $a_t$ from the history of observations and actions available at the current control step. Its objective is to maximize the expected discounted return over successive interactions,

\begin{equation}
J(\pi)=\mathbb E_\pi\!\left[\sum_{t=0}^{T-1}\gamma^t r_t\right].
\end{equation}

Here, $T$ is the number of control steps in a simulation episode and $\gamma$ is the discount factor. The reward $r_t$ evaluates swing and return quality, sensing and locomotion behavior, and whole-body motion costs. An episode ends on a fall or a timeout and may span multiple points. We measure task performance by actual return outcomes and the number of follow-up shots the opponent plays within a rally.

\subsection{Onboard Perception and Autonomous Striking}\label{sec:3.3}

We define onboard perception as acquiring information about the ball and the robot through sensors carried by the robot. Our intended deployment setting also requires localization without artificial court markers. The simulation models sensing from the level of camera detections and base pose estimates, providing the policy with noisy, intermittent, and delayed observations. Detecting tennis balls in real images and establishing a localization frame on a court without artificial markers are tasks for the perception front end.

Autonomous striking here means that the robot makes its own motion decisions and controls its whole body throughout a rally based on the incoming ball and its own state. The policy requires no explicit, handcrafted stroke instructions from an operator, a predefined rule, or an external planner specifying the contact point, impact time, racket orientation, or racket speed.

A policy given a ball trajectory can still decide how to strike. AutoStriking goes one step further by dispensing with an explicit trajectory forecast at execution time. A single closed-loop policy generates joint actions from observation features and the robot state at every control step. The robot can swing while moving into position or approach the next shot before completing its recovery. The relative motion of the ball and racket determines when and where contact occurs.

During training, the landing reward refers to a fixed region of the court. Approach and recovery rewards guide the base toward the incoming path and back to its starting position (Sections~\ref{sec:4.2} and~\ref{sec:4.3}). The policy receives no information about the opponent's position. Tactics for winning points, such as placing a shot based on the opponent's position or repositioning in anticipation of the opponent's likely response, lie outside the scope of this study.

\section{Method}\label{sec:4}

\begin{figure}[!htbp]
\centering
\includegraphics[width=\linewidth]{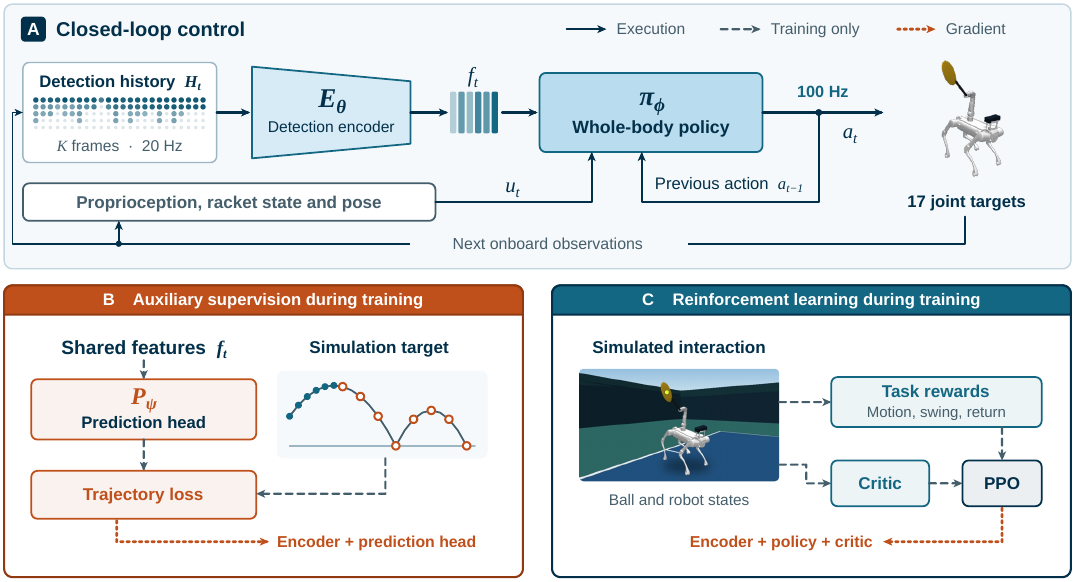}
\caption{\textbf{Control and prediction share a detection encoder.} A shows the execution loop. The encoder $E_\theta$ maps the detection history $H_t$ to features $f_t$ that the whole-body policy $\pi_\phi$ uses directly to generate actions. The matrix at the upper left comes from the simulation in Figure~\ref{fig:1}. Each column is a frame and each row is a candidate slot ranked by confidence. Darker colors indicate higher confidence. Light gray dots mark empty slots. B shows the auxiliary prediction head $P_\psi$ during training. The curve illustrates the target supplied by the simulator. C shows the reinforcement learning branch, which uses simulator states to compute rewards and estimate values. Gray dashed lines denote training-only data paths. Orange dotted arrows identify the modules updated by each branch.}\label{fig:2}
\end{figure}

Figure~\ref{fig:2}A shows the control loop at execution time. The policy uses features of the onboard detection history and information about the robot's own motion to generate whole-body joint targets. Base motion changes the camera view and the racket's reach, and new observations inform subsequent actions.

During training, ball motion provides two kinds of learning signals. The swing quality reward evaluates the swing the robot makes, and the return quality reward evaluates the outgoing ball. Auxiliary rewards for approach, observation, and recovery give feedback on earlier actions and transitions between strokes. We also supervise the detection encoder with the future path the incoming ball would follow without racket intervention. The rewards depend on how the robot plays the ball, whereas trajectory supervision is available even before the robot learns to make contact (Figure~\ref{fig:2}B–C).

\subsection{Generalized Impact Time and Swing Quality}\label{sec:4.1}

\begin{figure}[!htbp]
\centering
\includegraphics[width=\linewidth]{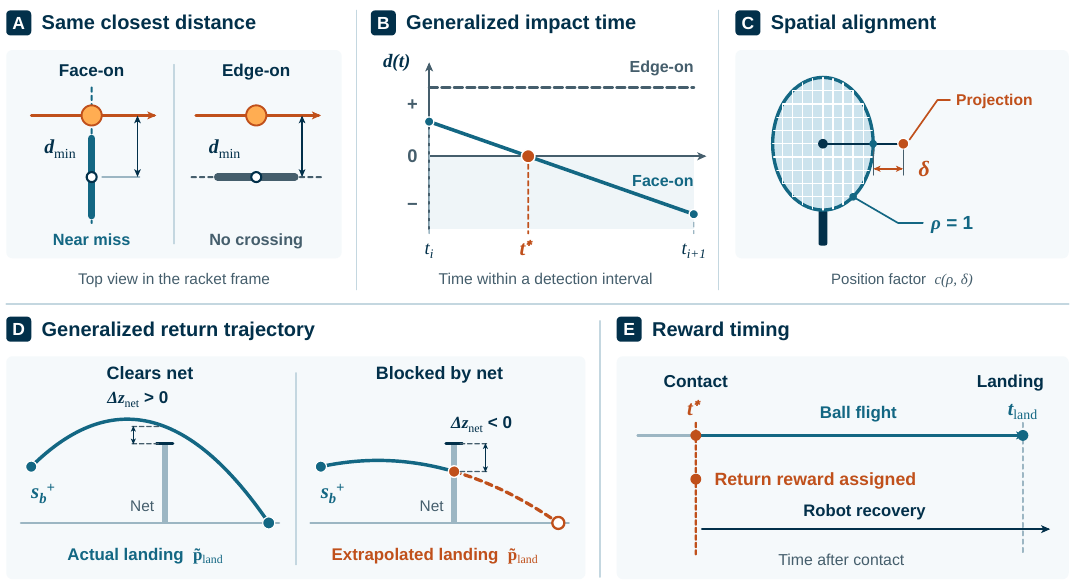}
\caption{\textbf{Relative motion determines when to evaluate the swing, and the post-impact state determines how to score the return.} A shows two missed swings from above at closest approach of the centers. B shows that only the face-on swing yields a change from positive to nonpositive signed gap in the illustrated interval. C shows the projection at a valid crossing time $t^\ast$ and its radial gap $\delta$ from the string-bed boundary. D propagates the post-impact state $s_b^+$ to first landing. The extrapolated and actual paths coincide when the ball clears the net. For a blocked return, the orange dashed line extends the path beyond the net to the landing position without obstruction. E shows a return that clears the net. We assign the reward at contact. The robot can begin recovery before the actual first landing at $t_{\mathrm{land}}$.}\label{fig:3}
\end{figure}

For a hit, we can measure the offset from the racket center at contact. When both swings miss, at what instant should we compare their errors? In Figure~\ref{fig:3}A, the ball center follows the same path relative to the racket center in both trials, giving the same minimum distance $d_{\min}$. Changing only the orientation of the racket turns a head-on near miss into a pass parallel to the face. To distinguish these swings, we use the orientation of the racket face to determine when to evaluate them.

\textbf{Timing the swing from a plane crossing.} We extend the string bed to a plane that moves and rotates with the racket. Let $\mathbf b(t)$ and $\mathbf p(t)$ denote the ball and racket centers, and let $r$ be the ball radius. Either face can strike. Within each detection interval we orient the unit normal $\mathbf n(t)$ toward the side occupied by the ball at the start of the interval. The signed gap between the ball surface and the plane is

\begin{equation}
d(t)=[\mathbf b(t)-\mathbf p(t)]^\top\mathbf n(t)-r.
\end{equation}

We detect a zero crossing of the signed gap as the ball approaches the plane. For each interval $(t_i,t_{i+1}]$ with $d(t_i)>0$ and $d(t_{i+1})\leq 0$, we interpolate to find a candidate time satisfying $d(\tau)=0$. Let $\mathcal C$ be the set of candidate times during the incoming phase. A projection of the ball center on or inside the string-bed boundary constitutes contact, denoted by $\mathcal H(\tau)$. A projection outside the string bed qualifies as a valid off-racket crossing, denoted by $\mathcal M(\tau)$, only if it passes checks on distance, incidence angle, speed, and direction (Appendices~\ref{sec:B.1} and~\ref{sec:B.3}).

We define the \textbf{generalized impact time} as the earliest of these events,

\begin{equation}
t^\ast=\min\bigl\{\tau\in\mathcal C:\mathcal H(\tau)\lor\mathcal M(\tau)\bigr\}.
\end{equation}

For a hit, $t^\ast$ is the time of physical contact. For a near miss, it marks when the ball surface reaches the extended plane, and the ball continues on its original path. If neither event occurs, $t^\ast$ is undefined and the swing earns zero credit. In Figure~\ref{fig:3}B the face-on swing produces a valid off-racket crossing, while the edge-on swing maintains a positive gap. Each shot earns swing credit at most once, with no advance specification of impact time.

\textbf{Spatial alignment.} At $t^\ast$, let $\xi,\eta$ be the offsets of the projected ball center along the major and minor axes of the string bed, with semiaxes $\ell_a,\ell_b$. The normalized radius is $\rho=\sqrt{(\xi/\ell_a)^2+(\eta/\ell_b)^2}$. For an off-racket crossing, the radial gap along the ray from the racket center through the projection is $\delta=(1-1/\rho)\sqrt{\xi^2+\eta^2}$ (Figure~\ref{fig:3}C). Write $[x]_+=\max(0,x)$. For events that pass the scoring checks, the position factor is

\begin{equation}
c=
\begin{cases}
1-\kappa_{\mathrm{in}}\rho, & \rho\leq 1,\\
\kappa_{\mathrm{out}}[1-\delta/\delta_0]_+, & \rho>1.
\end{cases}
\end{equation}

We choose $0<\kappa_{\mathrm{out}}<1-\kappa_{\mathrm{in}}<1$ so even a contact at the rim of the string bed has a higher position factor than any near miss. Credit for near misses decreases with the gap and vanishes at $\delta_0$. This ordering applies only to the position factor. An event that fails the scoring checks receives $c=0$, though a physical collision with the strings still counts as contact. Appendix~\ref{sec:B.3} gives the parameters and a worked example.

\textbf{Closing speed.} Even at the racket center, swinging into the ball and retreating with it can produce very different returns. We evaluate closing speed $v_n$ along the racket normal at the generalized impact time, using pre-impact velocities for actual contacts. To limit the incentive for excessive racket speed, we cap only the racket center's contribution toward the ball at $\bar v_r$. The swing quality reward is

\begin{equation}
v_n=\min(\dot{\mathbf p}^{\top}\mathbf n,\bar v_r)-\dot{\mathbf b}^{\top}\mathbf n,\qquad
R_{\mathrm{strike}}=\lambda_s\,c\,w_v(v_n)\,w_b\,w_s.
\end{equation}

Here $\lambda_s$ sets the scale of the swing reward. The speed factor $w_v$ increases linearly over its scoring range and then saturates. The stance factor $w_b$ discourages overextension, and the shoulder-distance factor $w_s$ discourages configurations in which the ball is too close to the arm mount.

\subsection{Generalized Return Trajectory and Immediate Return Evaluation}\label{sec:4.2}

Even a ball struck at the center of the racket can hit the net and fall short. Learning to control the outgoing ball therefore requires evaluating the flight produced by the collision. Following the immediate return evaluation in PACE \cite{ref5}, we assign this reward to the control step containing the actual impact. PACE's public implementation scores the distance between the predicted landing position and a designated point. We score relative to a region, allowing the policy to return the ball to different locations on the opponent's side.

\textbf{Why we can score the return immediately.} For a hit, $t^\ast$ is the contact time. The collision determines the ball's outgoing position, velocity, and angular velocity, collectively denoted by $s_b^+$. Given the flight dynamics and assuming no further contact with the robot or racket, the robot's subsequent recovery cannot change the ball's free flight. We can therefore evaluate the consequences of the swing from $s_b^+$ at the contact step, shortening the delay between action and feedback (Figure~\ref{fig:3}E). A miss has no post-impact state and receives zero return quality reward.

\textbf{Generalized return trajectory.} Let $\Phi_{\Delta t}$ map a post-impact state to the ball center position after an interval $\Delta t$ under gravity and the ball's aerodynamic drag, ignoring wind and obstruction by the net. Let $\tilde t_{\mathrm{land}}$ denote the first landing time under this model. For actual racket contacts, we define the \textbf{generalized return trajectory} as

\begin{equation}
\tilde{\mathbf b}(t)=\Phi_{t-t^\ast}(s_b^+),\qquad
t^\ast\leq t\leq \tilde t_{\mathrm{land}}.
\end{equation}

In still air with matching flight dynamics and no further contact, the extrapolated path coincides with the actual flight of a ball that clears the net. For a blocked return, the same map extends the flight beyond the net to its first landing (Figure~\ref{fig:3}D). In both cases we retain the position and height of the physical net as references for scoring.

\textbf{Clearance and landing position.} If the extrapolated path reaches the net plane before first landing, let $t_{\mathrm{net}}$ be the crossing time and $H_{\mathrm{net}}$ the net height. The signed clearance $\Delta z_{\mathrm{net}}$ measures the height of the bottom of the ball relative to the top of the net. The first landing position $\tilde{\mathbf p}_{\mathrm{land}}$ is the horizontal position of the ball center at landing. We compute the return reward as

\begin{equation}
\begin{aligned}
\Delta z_{\mathrm{net}} &= \tilde b_z(t_{\mathrm{net}})-r-H_{\mathrm{net}},\qquad
\tilde{\mathbf p}_{\mathrm{land}}=\tilde{\mathbf b}_{xy}(\tilde t_{\mathrm{land}}),\\
R_{\mathrm{return}} &= \lambda_h\,g_h(\Delta z_{\mathrm{net}})+
\lambda_p\,g_p(\tilde{\mathbf p}_{\mathrm{land}}).
\end{aligned}
\end{equation}

Here $g_h$ scores clearance and $g_p$ scores landing position relative to the target region, with weights $\lambda_h,\lambda_p$. The clearance term distinguishes shortfalls below the net and jumps when the ball just clears it. If the ball lands before reaching the net plane, clearance is undefined and we set the entire clearance term to zero. We compute the landing term separately, allowing negative scores outside the court. Two returns stopped at the same height can thus receive different scores through their extrapolated landings. The simulator retains net collisions when judging the actual outcome, so both returns count as failures.

\subsection{Auxiliary Guidance for Approach, Observation, and Recovery}\label{sec:4.3}

When the robot is far from the ball's path, a step in the right direction may still leave the ball beyond the racket's reach. We provide feedback on these early actions by measuring progress of the base toward the incoming path.

\textbf{Approach progress.} We extrapolate the incoming ball's horizontal direction to a reference line parallel to the baseline and use the intersection $\mathbf p_t^{\mathrm{ref}}$ to guide base motion. The line lies 1 m behind the baseline. Let $\mathbf p_t^{\mathrm{base}}$ be the horizontal base position, $\varepsilon$ the radius within which further approach earns no credit, and $\lambda_m$ the reward per unit of progress.

\begin{equation}
\begin{aligned}
d_{\varepsilon}(\mathbf x,\mathbf p) &= [\lVert\mathbf x-\mathbf p\rVert_2-\varepsilon]_+,\\
r_{\mathrm{move},t} &= \lambda_m\bigl[
 d_{\varepsilon}(\mathbf p_{t-1}^{\mathrm{base}},\mathbf p_t^{\mathrm{ref}})
 -d_{\varepsilon}(\mathbf p_t^{\mathrm{base}},\mathbf p_t^{\mathrm{ref}})\bigr].
\end{aligned}
\end{equation}

Both distances use the current reference $\mathbf p_t^{\mathrm{ref}}$, so moving the reference alone earns no reward. This point is computed from the true ball state only for scoring during training. The reward favors base motion toward a particular region, while the actual motion determines when and where the racket meets the ball.

\textbf{Observation, recovery, and motion costs.} During the incoming flight, we reward pointing the cameras toward the ball. We relax this requirement as the ball approaches the base to avoid restricting the swing. At other times, the robot is encouraged to face the opponent's half and recover its starting position. We also account for posture, joint loads, base velocity, and acceleration. Appendix~\ref{sec:B.3} defines the rewards. Training thus guides motion explicitly while leaving the footstep sequence, the relative timing of leg and arm movements, and the swing trajectory for each shot unspecified.

\subsection{From Onboard Observations to Whole-Body Actions}\label{sec:4.4}

\textbf{Heterogeneous stereo sensing.} We mount two stereo rigs at the front of the base. The telephoto lenses increase the apparent size and disparity of distant balls, while the wide-angle lenses provide a broader field of view for close-range swings (Figure~\ref{fig:A1}). The rigs synchronize their exposures and perform stereo matching independently. The front end normalizes image measurements with the intrinsics of each camera and retains the sensor identity and detection confidence when merging candidates.

\textbf{Observation history.} Each frame retains up to five candidates ranked by confidence. A stereo match yields a 3D position. For a monocular detection, we retain the viewing direction and flag the missing depth. The robot may have moved substantially between exposure and delivery. Using the estimated base pose at exposure, we express candidate positions, viewing directions, and camera poses in court coordinates and retain both exposure and delivery times. The window holds the latest $K=24$ frames, covering approximately 1.2 s. A delivered frame with no candidates still occupies a slot in the window. A mask identifies history slots that have yet to be filled.

\textbf{Whole-body policy.} The detection encoder $E_\theta$ maps the history of received detections $H_t$ to shared features $f_t$. The whole-body policy $\pi_\phi$ conditions its action distribution on these features, the robot state information $u_t$, and the previous action $a_{t-1}$. A recurrent policy also receives the previous internal state $h_{t-1}$ and updates it to $h_t$ at the current step. A stateless policy omits this argument. During training, we sample actions according to

\begin{equation}
f_t=E_\theta(H_t),\qquad
a_t\sim\pi_\phi\!\left(\cdot\mid f_t,u_t,a_{t-1},h_{t-1}\right).
\end{equation}

The two stereo rigs capture synchronized frames at 20 Hz. The policy updates its action at 100 Hz. Even when no new frame arrives, it can use updated state information $u_t$, including base angular velocity, gravity direction, joint positions and velocities, the estimated base pose, and the racket state from forward kinematics.

Our experiments use a Transformer \cite{ref33} to encode the detection history and a recurrent whole-body policy. We sample from a diagonal Gaussian during training and use the mean $a_t=\mu_t$ during evaluation. Scaling each action component and adding it to the reference stance gives targets for 17 joints, with 12 in the legs and 5 in the arm. Appendices~\ref{sec:A.2} and~\ref{sec:A.3} give the architecture and optimization settings.

\subsection{Supervising Perception with Future Ball Trajectories}\label{sec:4.5}

We supervise the detection encoder with the future trajectory the ball would follow without intervention by the racket. For a given incoming ball, the same physical process generates the target regardless of when the robot swings or whether it makes contact. Misses therefore provide supervision for incoming motion while the policy remains free to explore different strokes.

During training, an auxiliary prediction head reads the same features as the control policy. Its output $\hat y_t=P_\psi(f_t)$ includes predictions of the current ball state, future positions, and landing information. The simulator generates the targets by propagating trajectories with the sampled physical parameters of each ball. The encoder cannot observe the global localization error directly. To avoid requiring it to recover that error, we preserve the true geometry of the ball relative to the base and transform the targets into court coordinates using the estimated base pose, consistent with the detection inputs.

For each scalar target, the head outputs a mean and a log variance. It also predicts whether the current sample qualifies for supervision. The trajectory regression loss applies during the incoming phase when at least two frames containing true ball detections have arrived and the simulator can determine the time of the second bounce (Appendix~\ref{sec:A.2}). All samples contribute to validity classification. The auxiliary loss updates the prediction head $P_\psi$ and the encoder $E_\theta$. The control policy $\pi_\phi$ uses detection confidence from the front end. It receives none of the predicted trajectories, variances, or validity estimates.

\subsection{Joint Training and Policy Execution}\label{sec:4.6}

We train the policy from scratch using proximal policy optimization (PPO) \cite{ref34} and generalized advantage estimation \cite{ref35}. Training uses an asymmetric actor–critic architecture \cite{ref36}. The actor always observes noisy, delayed inputs. A separate critic also receives true base and ball states to estimate returns. Let $\mathcal L_{\mathrm{PPO}}$ denote the objective comprising the clipped policy loss, value loss, and entropy regularization. The joint loss is

\begin{equation}
\mathcal L=\mathcal L_{\mathrm{PPO}}
          +\lambda_{\mathrm{aux}}\mathcal L_{\mathrm{aux}}
          +\mathcal L_{\mathrm{smooth}}.
\end{equation}

The loss $\mathcal L_{\mathrm{aux}}$ supervises incoming trajectory prediction with weight $\lambda_{\mathrm{aux}}=0.2$. The term $\mathcal L_{\mathrm{smooth}}$ penalizes first and second differences of the action means across successive control steps. Policy gradients and gradients from the prediction loss both update $E_\theta$. Training uses no motion demonstrations or teacher policy. At execution time we remove the prediction head and retain the encoder, the whole-body policy, and their input processing.

Early in training, we preferentially sample shots that demand little lateral motion so the policy can learn from actual contact. We then expand the range of shots based on the recent contact rate. Because policy performance drives the curriculum, the same number of training iterations can expose different policies to different incoming shots. We therefore evaluate separately after training and examine curriculum progression when interpreting the effects of training signals.

\section{Experiments}\label{sec:5}

We first examine whether the robot can sustain rallies after large displacements. We then examine swing and return feedback, the representation of incoming shots, and approach guidance. Finally, we use additional replays to test which motion cues are consistent with the direction of early lateral movement.

\subsection{Platform and Evaluation Protocol}\label{sec:5.1}

\textbf{Platform and onboard observations.} We run parallel simulations using MuJoCo and mjlab \cite{ref37,ref38}. The robot model combines a Unitree B2 quadruped, the first five joints of a back-mounted D2 arm, and a racket fixed to the end of the arm. We use a 2 ms physics step and update control commands every five physics steps. The simulated singles court measures 23.77 m by 8.23 m, with a uniform net height of 0.914 m.

The camera model projects the ball using the true base pose at exposure and simulates detection noise, missed detections, false positives, and transmission delays. The transformation back to court coordinates uses a pose estimate subject to bias and drift. Turning therefore changes what the robot sees, and localization error affects its spatial interpretation of the same measurement. We retain sensing noise, actuation delays, and dynamics perturbations during evaluation. Appendices~\ref{sec:A.1} and~\ref{sec:B.1} give the sensing and dynamics parameters.

\textbf{Incoming shots and virtual opponent.} The virtual opponent plays the opening shot from the backcourt. It can then strike again only within a feasible interval along the robot's actual return trajectory. Incoming shots have initial speeds of 10–20 m/s. Candidate trajectories span the singles court laterally and concentrate near the robot's baseline in depth. The opponent filters candidates for predicted reachability based on the robot's position at shot selection. Successive strokes are thus connected by the actual ball flight, and the robot's current position affects the distribution of follow-up shots. Appendix~\ref{sec:B.2} details the selection procedure.

\textbf{Lateral demand.} Let $y_0$ be the lateral base coordinate when the opponent strikes and $y_\ell$ the lateral coordinate at which the nominal ball trajectory intersects the reference line 1 m behind the baseline. We denote the absolute difference, which we call the lateral distance, by $d_{\mathrm{lat}}$. Let $T_\ell$ be the estimated flight time from the opponent's stroke to the reference line. We define the required mean lateral speed as

\begin{equation}
d_{\mathrm{lat}}=|y_\ell-y_0|,\qquad v_{\mathrm{req}}=\frac{d_{\mathrm{lat}}}{T_\ell}.
\end{equation}

We assign incoming shots to five lateral demand tiers based on $v_{\mathrm{req}}$ with thresholds of 0.3, 0.6, 0.9, and 1.2 m/s. A shot exactly at a threshold belongs to the lower tier. Both $d_{\mathrm{lat}}$ and $v_{\mathrm{req}}$ are determined at the opponent's stroke. The robot can strike on either side of the reference line, and the arm can cover part of the lateral distance. To measure actual motion, we separately compute the net horizontal base displacement $D$ from the opponent's stroke to racket contact, including both lateral and longitudinal components.

\textbf{Independent training and evaluation.} We trained the full policy from scratch with seeds 42 and 43 for 10,000 iterations, collecting 48 control steps on each of 4,096 parallel courts per iteration. We report paired results in that seed order. We repeated the approach reward comparison with seed 44. We also continued the full run for seed 42 and the runs without the approach reward for seeds 42 and 43 to 20,000 iterations. We report the replication and continuations separately from Figure~\ref{fig:4} and Table~\ref{tab:2}. Later checkpoints do not add independent training runs.

We evaluate each checkpoint using the mean of its action distribution and the same pool of 8,192 candidate opening shots. We run three evaluations with seeds 11, 12, and 13. In each evaluation the opponent may launch shots for 6,000 control steps (60 s) on 256 parallel courts. Episodes have a 45 s time limit checked every 48 control steps. A fall or a detected timeout resets the environment. After the launch window closes, balls already in play continue until their outcomes are resolved or the environment resets. The opponent launches no further shots.

\textbf{Counting and comparison.} In formal evaluations, contact, net-clearance, and in-bounds rates use all launched incoming shots as the denominator. We retain events observed before an interruption and give no credit for unresolved outcomes. Follow-up shots count only balls the opponent actually plays. We aggregate event counts across the three evaluations of each policy and sum numerators and denominators separately when pooling policies. Shots within a point are dependent. Even with a common opening-shot pool, each return changes the conditions of the opponent's next stroke. The matched analysis in Section~\ref{sec:5.6} uses only the first ball played on each court at the start of each evaluation.

We also examine early learning through training logs. Actions during training include exploration noise. Logged rates use the number of balls whose incoming phase ended during the reporting window. Contact and landing can fall in different windows, so counts within a window need not refer to the same balls. We selected training windows retrospectively. Appendix~\ref{sec:C.5} details the training seeds, denominators, and loss definitions for these comparisons.

\subsection{Autonomous Tennis Rallying}\label{sec:5.2}

Both full policies sustained autonomous rallies with simulated onboard sensing (Table~\ref{tab:2}). Across 28,768 incoming balls, the robot made contact 26,274 times, cleared the net 24,567 times, and returned 23,990 balls in bounds. The 7.9 percentage point gap between contact and in-bounds rates includes both unsuccessful returns and environment interruptions (Section~\ref{sec:5.4}).

\begin{table}[!htbp]
\centering
\caption{\textbf{Per-shot performance and rally length for the full policies in closed-loop simulation.} Counts for each training seed aggregate three evaluation seeds. Per-shot rates use all launched balls. Each opening shot starts a point. We divide the number of follow-up shots by the number of opening shots, retaining all exchanges before interruptions. The pooled row weights each metric by its denominator.}\label{tab:2}
\small\setlength{\tabcolsep}{3pt}\renewcommand{\arraystretch}{1.18}
\begin{tabular*}{\linewidth}{@{}@{\extracolsep{\fill}}lrrrrrr@{}}
\toprule
{\bfseries Training seed} & {\bfseries Shots} & {\bfseries Contact} & {\bfseries Net clearance} & {\bfseries In bounds} & {\bfseries Points} & {\bfseries Follow-up shots per point} \\
\midrule
42 & 14,416 & 89.6\% & 82.1\% & 80.0\% & 3,716 & 2.88 \\
43 & 14,352 & 93.0\% & 88.7\% & 86.8\% & 2,756 & 4.21 \\
Pooled & 28,768 & 91.3\% & 85.4\% & 83.4\% & 6,472 & 3.44 \\
\bottomrule
\end{tabular*}
\end{table}

Figure~\ref{fig:4}A shows observed rally lengths. For seed 42, 736 of 3,716 points included at least five follow-up shots. For seed 43, 817 of 2,756 points met this criterion. Across the two policies, 623 points included at least ten follow-up shots. Of all 6,472 points, 1,482 ended in an environment interruption. We count the exchanges observed before interruption.

The launch window affects the drop from $k=4$ to $k=5$ in Figure~\ref{fig:4}A. Of 1,083 points with exactly four follow-up shots, 708 (65.4\%) ended with a return confirmed in bounds only after the window closed, when the opponent could no longer play another shot. This drop therefore cannot establish how well the robot handles a fifth follow-up shot (Appendix~\ref{sec:C.1}).

The robot returned 5,157 of 6,472 opening shots (79.7\%) and 18,833 of 22,296 follow-up shots (84.5\%) in bounds. A follow-up shot requires both a valid preceding return and an opportunity for the opponent to continue. The two rates therefore describe different shot distributions. Their difference alone cannot establish that the policy improves from stroke to stroke within a rally.

\textbf{Motion costs.} Training penalizes motion beyond specified thresholds, but brief excursions remain possible during execution. For training seeds 42 and 43, horizontal base speed exceeded 2 m/s for 0.5\% and 1.4\% of the time, respectively. Filtered horizontal acceleration exceeded 2 m/s² for 3.9\% and 7.5\% of the time. The two policies fell 61 and 24 times. The policy with the higher in-bounds rate fell less often but spent longer above the motion thresholds.

\textbf{Variation across training runs.} With policy weights fixed, in-bounds rates across evaluation seeds ranged from 79.6\% to 80.4\% and from 86.5\% to 87.1\% for the two policies. The difference between independent training runs exceeded the variation across evaluation seeds for either policy. The relationship between lateral demand and success also varied by policy. From lowest to highest demand, in-bounds rates were 72.0\%, 79.5\%, 84.4\%, 84.5\%, and 82.9\% for seed 42 and 89.8\%, 89.2\%, 85.8\%, 84.3\%, and 78.4\% for seed 43. Lateral demand characterizes part of the locomotion burden but omits longitudinal displacement, available space for the arm swing, and the robot's posture at the end of the preceding stroke.

We also completed two training runs with a narrower initial curriculum under the same speed constraints. Starting at 0.3 m/s and increasing difficulty when the recent contact rate reached 0.6 yielded in-bounds rates of 43.3\% for training seed 43 and 89.9\% for seed 44. The main experiment raised both the initial limit and the progression threshold, with only one training seed in common. There are too few repetitions to determine whether these curriculum changes improve training stability.

\subsection{Successive Returns After Large Displacements}\label{sec:5.3}

A long rally can consist entirely of balls close to the robot, and a large displacement may occur only on the final stroke. We first examine the lateral speed demanded by follow-up shots. We then use actual base displacement to determine whether the robot can move substantial distances on two successive successful strokes.

\begin{figure}[!htbp]
\centering
\includegraphics[width=\linewidth]{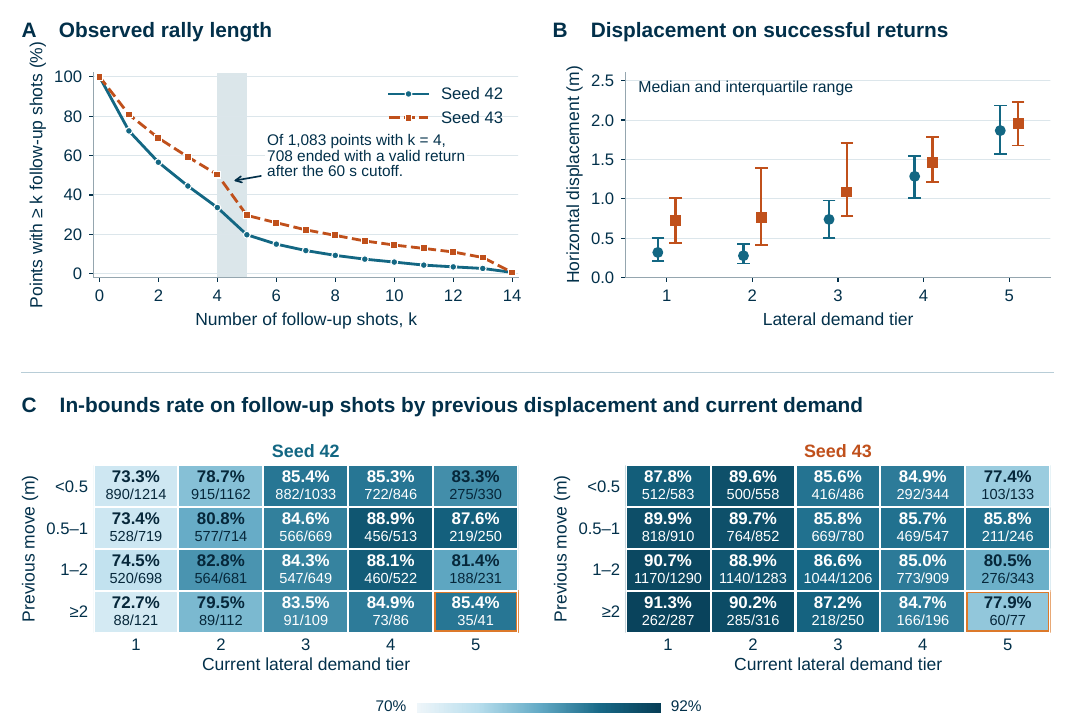}
\caption{\textbf{The robot can return shots demanding rapid lateral motion after a large displacement.} A shows the fraction of points with at least $k$ observed follow-up shots. Shading marks the range strongly affected by closure of the launch window (Section~\ref{sec:5.2}). B divides opening and follow-up shots into five tiers of increasing lateral demand. Points and vertical bars show the median and interquartile range of net horizontal base displacement for successful returns. C includes only follow-up shots within the same point. Rows group actual displacement on the preceding stroke into intervals inclusive of the lower bound and exclusive of the upper bound. Columns group the current shot by lateral demand. Cells show the in-bounds rate and the number of in-bounds returns divided by the number of follow-up shots. Both training seeds share a color scale. Orange boxes mark shots in the highest lateral demand tier following a displacement of at least 2 m. The policies returned 95/118 of these shots in bounds.}\label{fig:4}
\end{figure}

\textbf{Follow-up shots with high lateral demand.} Figure~\ref{fig:4}B includes both opening and follow-up shots. Among successful returns, median net horizontal base displacement increased from 0.32 m in the lowest lateral demand tier to 1.87 m in the highest for seed 42, and from 0.73 m to 1.95 m for seed 43. For follow-up shots in the highest tier ($v_{\mathrm{req}}>1.2$ m/s), the first policy returned 717/852 in bounds and the second returned 650/799. The pooled rate was 82.8\% (1,367/1,651), with a median displacement of 1.82 m on these successful returns.

\textbf{The next shot after a large displacement.} We define a large displacement as $D\geq 2$ m, approximately one quarter of the width of a singles court. A total of 655 points included at least five follow-up shots and at least one successful return after a large displacement. To determine whether large displacements occurred only at the end of rallies, we examined the exchange immediately following each such return.

The robot made 1,703 successful returns after large displacements. The opponent played a follow-up shot on 1,595 of these occasions (bottom row of Figure~\ref{fig:4}C). The policy trained with seed 42 returned 376 of the next 469 shots in bounds (80.2\%). For seed 43 the rate was 991/1,126 (88.0\%). Pooling by follow-up shot gives an in-bounds rate of 85.7\%, with seed 43 contributing 70.6\% of the samples. Weighting the two policies equally gives 84.1\%.

Of these follow-up shots, 118 fell in the highest lateral demand tier. The first policy returned 85.4\% (35/41) in bounds and the second 77.9\% (60/77). On all 95 successful returns, the robot faced high lateral demand immediately after a large displacement.

\textbf{Large displacements on consecutive strokes.} The robot can sometimes return a shot with high lateral demand by extending its arm. We therefore imposed a stricter criterion. Both consecutive returns had to land in bounds with at least 2 m of net horizontal base displacement on each stroke. The first policy achieved 21 such pairs and the second 68, for a total of 89 pairs across 83 rallies. The policy trained with seed 43 also met the criterion on three consecutive strokes in four rallies. We count adjacent strokes with a sliding window, so a sequence of three contributes two pairs (Appendix~\ref{sec:C.1}).

\textbf{Visibility during motion.} From per-shot exposure records we compute the fraction of incoming frames in which the ball lies within the geometric field of view of at least one camera. Excluding the initial period of invisibility after each launch, the fraction was 92.4\% for both seeds (392,654/424,815 and 395,165/427,513). For follow-up shots in the highest lateral demand tier, the corresponding fractions were 94.5\% and 93.4\%. High lateral demand can thus coincide with extensive visual coverage. A ball within the field of view may still go undetected, and a detection may arrive too late to influence the current action.

These per-stroke analyses group existing records retrospectively. The next-shot rate after a large displacement is conditional on the opponent actually playing another ball, and the opponent selects shots based on the robot's position. These rates therefore cannot identify the causal effect of displacement on next-shot performance.

\subsection{From Racket Contact to Valid Returns}\label{sec:5.4}

Can the policy learn to control the outgoing ball if the two task rewards score only contact and a successful return? For training seed 42, we retained the auxiliary rewards for approach, observation, and recovery, as well as trajectory supervision and the curriculum rules. We gave zero credit for misses and nearly fixed credit for contacts that passed the scoring checks. The return reward was paid only when the ball actually landed in bounds.

\begin{table}[!htbp]
\centering
\caption{\textbf{Contact and return events during training with the same seed.} Each row aggregates one training window. Both rates use the number of incoming phases resolved in that window. We count actual events in the simulator. Predicted landings and reward values do not enter the in-bounds count.}\label{tab:3}
\small\setlength{\tabcolsep}{3pt}\renewcommand{\arraystretch}{1.18}
\begin{tabular*}{\linewidth}{@{}@{\extracolsep{\fill}}llrrrrrr@{}}
\toprule
{\bfseries Iterations} & {\bfseries Scoring} & {\bfseries Resolved} & {\bfseries Contacts} & {\bfseries Contact rate} & {\bfseries Cleared net} & {\bfseries In bounds} & {\bfseries In-bounds rate} \\
\midrule
701–850 & Full & 78,744 & 44,597 & 56.64\% & 27,363 & 19,039 & 24.178\% \\
701–850 & Outcome & 78,661 & 44,903 & 57.08\% & 33 & 18 & 0.023\% \\
1,201–1,500 & Full & 157,525 & 111,259 & 70.63\% & 78,246 & 65,566 & 41.623\% \\
1,201–1,500 & Outcome & 155,430 & 122,440 & 78.78\% & 47 & 18 & 0.012\% \\
\bottomrule
\end{tabular*}
\end{table}

During iterations 701–850, both curricula capped lateral demand at 0.6 m/s. Contact rates differed by less than one percentage point, yet the counts of returns clearing the net had already diverged (Table~\ref{tab:3}). During iterations 1,201–1,500, the policy trained with outcome scoring reached a higher contact rate but recorded only 18 in-bounds returns. By then the curricula had advanced at different rates in response to each policy's contact rate. These windows reveal a separation between contact frequency and successful returns early in training. The comparison covers one seed and changes both rewards together. It cannot establish final performance or isolate the contribution of either reward.

\textbf{Errors on missed swings.} Across the full policies, 2,494 incoming shots had no recorded racket contact. Of these, 1,302 produced a valid off-racket crossing. Recomputing the radial gap $\delta$ as defined in Section~\ref{sec:4.1} gives a median of 3.23 cm, with 794 gaps below 5 cm. Among the remaining shots, 140 struck the robot's body, 282 went unhit before the second bounce, and 770 were interrupted before a final decision. Of the shots without recorded contact, only valid off-racket crossings defined a time at which to measure swing error.

\textbf{Outcomes after contact.} Of 2,284 contacts without a recorded in-bounds return, 1,379 failed to clear the net, 388 cleared the net but landed out, 7 involved a second racket contact, and 510 remained unresolved after an environment interruption. Of the returns that failed to clear the net, 286 landed before reaching the net plane and 1,093 were stopped by the net. For 300 of the latter, the bottom of the ball was less than 10 cm below the top of the net. All of these blocked returns counted as failures. During training, the clearance term still distinguishes their clearance deficits, while the first landing position on the generalized return trajectory provides information about return direction and range.

\textbf{Time from contact to landing.} For the 23,990 in-bounds returns, we subtracted the contact step from the first landing step. The minimum interval was 71 control steps, the median was 108 steps (1.08 s), and the interquartile range was 1.02–1.15 s. A training rollout spans 48 steps (0.48 s). Even the shortest interval exceeded one rollout, and the median exceeded two.

\subsection{Trajectory Prediction and Whole-Body Control}\label{sec:5.5}

How does trajectory prediction affect the ability to return the ball? We first vary supervision while holding the execution architecture fixed. We then compare systems that supply different information about the incoming ball to the controller.

\textbf{Supervision during training.} We removed trajectory supervision by setting its loss weight to zero and keeping all other settings fixed. Both groups used detection features directly at execution time. After 10,000 iterations, removing supervision reduced in-bounds rates from 80.0\% and 86.8\% to 19.3\% and 33.1\% across the two seeds (Table~\ref{tab:4}). The policies trained without supervision also made contact less often. Their curricula ended at lateral demand limits of 0.686 m/s and 1.102 m/s, both short of the full range. The fixed-budget comparison includes the resulting difference in exposure to difficult shots. Appendix~\ref{sec:C.2} reports a separate comparison in an earlier configuration.

\begin{table}[!htbp]
\centering
\caption{\textbf{Effect of trajectory supervision on closed-loop returns.} Each row aggregates three evaluation seeds for one independent training run under the protocol in Section~\ref{sec:5.1}. Neither group used the prediction head at evaluation. The last column counts in-bounds returns out of all opening and follow-up shots in the highest lateral demand tier.}\label{tab:4}
\small\setlength{\tabcolsep}{3pt}\renewcommand{\arraystretch}{1.18}
\begin{tabular*}{\linewidth}{@{}@{\extracolsep{\fill}}llrrrrrr@{}}
\toprule
{\bfseries Seed} & {\bfseries Supervision} & {\bfseries Shots} & {\bfseries Contacts} & {\bfseries Contact rate} & {\bfseries In bounds} & {\bfseries In-bounds rate} & {\bfseries Top tier} \\
\midrule
42 & On & 14,416 & 12,923 & 89.6\% & 11,530 & 80.0\% & 1,096/1,322 \\
42 & Off & 14,955 & 4,107 & 27.5\% & 2,891 & 19.3\% & 9/1,696 \\
43 & On & 14,352 & 13,351 & 93.0\% & 12,460 & 86.8\% & 920/1,174 \\
43 & Off & 14,259 & 6,726 & 47.2\% & 4,713 & 33.1\% & 114/1,578 \\
\bottomrule
\end{tabular*}
\end{table}

\textbf{Inputs at execution time.} Given the benefit of trajectory supervision during training, should the controller also receive the predictions directly? We examined a variant that passes predicted means, log variances, and a validity probability to the controller. Control gradients stop at the predictor output. The predictor and policy train concurrently, with the predictor updated only by trajectory supervision.

During iterations 1,101–1,200, the separate predictor achieved lower trajectory losses than the full method for both seeds. Yet its training contact rates were 40.09\% and 39.00\%, compared with 70.61\% and 73.93\% for the full method (Appendix~\ref{sec:C.5}). The loss depends on both residuals and variances, and each policy collects its own observations. Lower training loss does not establish greater accuracy in physical units. In this window it also did not translate into higher contact rates.

\textbf{Explicit state estimates and striking commands.} We trained two additional systems. In one, the policy receives ball state estimates from an extended Kalman filter and a trajectory extrapolated from those estimates. In the other, a planner updates the ball state from simulator ground truth subject to camera visibility, selects an impact point, and specifies racket orientation and velocity. Both systems omit the detection encoder and trajectory supervision. The planner system also replaces approach guidance with a command tracking reward.

\begin{table}[!htbp]
\centering
\caption{\textbf{Closed-loop performance across systems with different sources of ball information.} Each system trained for 10,000 iterations with seed 42. Counts pool three evaluation seeds. The highest tier column reports in-bounds returns over incoming shots in that tier. The planner uses visibility-gated ground truth.}\label{tab:5}
\small\setlength{\tabcolsep}{3pt}\renewcommand{\arraystretch}{1.18}
\begin{tabular*}{\linewidth}{@{}@{\extracolsep{\fill}}lrrrrr@{}}
\toprule
{\bfseries System} & {\bfseries Shots} & {\bfseries Contact} & {\bfseries In bounds} & {\bfseries Highest tier} & {\bfseries Falls} \\
\midrule
Full policy & 14,416 & 89.6\% & 80.0\% & 1,096/1,322 & 61 \\
Planner commands & 13,665 & 87.4\% & 78.6\% & 1,001/1,195 & 21 \\
Filtered ball state & 15,112 & 16.8\% & 10.7\% & 0/2,149 & 375 \\
\bottomrule
\end{tabular*}
\end{table}

The full policy and the planner system differed by 1.4 percentage points in overall in-bounds rate (Table~\ref{tab:5}). The policy using filtered states recorded valid off-racket crossings on 10,173 of 15,112 shots. Its curriculum never advanced beyond a lateral speed requirement of 0.6 m/s. To examine estimation error separately, we supplied identical detections to the filter and the full policy’s auxiliary prediction head. Extrapolating both state estimates by 0.3 s with the same flight model yielded median position errors of 0.87 m for the filter and 0.20 m for the head on matched steps with filter lock (Appendix~\ref{sec:C.6}).

\subsection{Approach Guidance and Impact Timing}\label{sec:5.6}

The approach reward guides the base toward the intersection of the ball path with a reference line behind the baseline. To test how this guidance affects learning and impact timing, we set $\lambda_m$ in Section~\ref{sec:4.3} to zero (see Table~\ref{tab:8} for the full setting). We retained trajectory supervision and feedback on visibility, recovery, and stance at contact.

\begin{table}[!htbp]
\centering
\caption{\textbf{Return performance with and without the approach reward.} The first six rows are independent runs of 10,000 iterations. The last three are continuations to 20,000 iterations. The top tier includes opening and follow-up shots. The final column covers only follow-up shots after a successful return with at least 2 m of displacement.}\label{tab:6}
\small\setlength{\tabcolsep}{3pt}\renewcommand{\arraystretch}{1.18}
\begin{tabular*}{\linewidth}{@{}@{\extracolsep{\fill}}llrrrrr@{}}
\toprule
{\bfseries Seed} & {\bfseries Approach reward} & {\bfseries Shots} & {\bfseries Contact} & {\bfseries In bounds} & {\bfseries Top tier} & {\bfseries After large displacement} \\
\midrule
42 & On & 14,416 & 89.6\% & 80.0\% & 82.9\% & 80.2\% \\
42 & Off & 14,859 & 63.2\% & 49.7\% & 44.5\% & 60.1\% \\
43 & On & 14,352 & 93.0\% & 86.8\% & 78.4\% & 88.0\% \\
43 & Off & 14,949 & 66.4\% & 49.8\% & 35.8\% & 56.6\% \\
44 & On & 14,029 & 93.1\% & 84.8\% & 81.4\% & 87.0\% \\
44 & Off & 16,014 & 94.0\% & 88.8\% & 78.6\% & 92.5\% \\
42 & On, extended & 14,580 & 92.3\% & 85.6\% & 87.8\% & 88.5\% \\
42 & Off, extended & 15,737 & 87.0\% & 77.7\% & 70.9\% & 85.5\% \\
43 & Off, extended & 15,774 & 90.5\% & 80.6\% & 69.7\% & 81.7\% \\
\bottomrule
\end{tabular*}
\end{table}

\textbf{Learning progress.} After 10,000 iterations, removing the approach reward reduced the overall in-bounds rate by 30.3 and 37.0 percentage points for seeds 42 and 43 (Table~\ref{tab:6}). Neither run without the reward met the prespecified criterion (Appendix~\ref{sec:C.3}). For seed 44 the curricula advanced at similar rates, and removing the reward increased the in-bounds rate from 84.8\% to 88.8\%. Policies trained without the approach reward learned to strike on the move in all three runs.

\textbf{When do large movements occur?} At 20,000 iterations, seed 42 achieved in-bounds rates of 85.6\% with the reward and 77.7\% without it. Among successful returns with at least 2 m of displacement, opening shots accounted for 185/486 and 1,106/1,122, respectively. The policies produced 17 and 3 consecutive pairs meeting both criteria. The opponent selects shots based on the robot's position, so the policies may face different follow-up shots.

\textbf{Impact timing.} For 110 matched opening shots, we compared timing whenever both policies made contact, retaining unsuccessful returns. At 10,000 iterations, the policies without the reward made earlier contact in 46/47, 44/44, and 69/69 pairs for seeds 42, 43, and 44. They also reached fewer balls in this set (Appendix~\ref{sec:C.3}).

\subsection{Lateral Motion Before Ball Arrival}\label{sec:5.7}

\textbf{Motion before the ball arrives.} Without an explicit forecast at execution time, does the robot follow the ball's current position or move toward its future path? We examine the full policies and those trained without the approach reward for seeds 42 and 43. Both groups retain trajectory supervision and the direct path from detection features to actions (Table~\ref{tab:7}).

We ran one additional closed-loop replay of each of the four policies at 10,000 iterations, recording the motion of both ball and base at every step. We used only opening shots with evaluation seed 11, retaining shots that subsequently ended in failure. We kept these per-shot records separate from the main evaluations.

We take the longitudinal position of the base at launch as a reference depth. The \textbf{reference side} is the side of the initial base position on which the nominal ball trajectory is predicted to cross that depth. Approximately 0.9 s after launch, we examine two situations in which directional cues conflict. In the first, the ball is still on the opposite side and moving toward the reference side. In the second, it is on the reference side and moving away from it but is predicted to remain on that side when it reaches the reference depth. For both groups, we define left and right relative to the base at launch and count the direction of lateral base velocity at the observation time (Appendix~\ref{sec:C.4}).

\begin{table}[!htbp]
\centering
\caption{\textbf{Direction of base motion in the additional replays.} Each fraction counts opening shots with lateral base velocity toward the reference side out of all qualifying opening shots. Opposite position and opposing velocity denote the two cases above. The median velocity uses all samples in the first group, with positive values toward the reference side. Each row comes from a separate closed-loop replay.}\label{tab:7}
\small\setlength{\tabcolsep}{3pt}\renewcommand{\arraystretch}{1.18}
\begin{tabular*}{\linewidth}{@{}@{\extracolsep{\fill}}llrrr@{}}
\toprule
{\bfseries Seed} & {\bfseries Approach reward} & {\bfseries Opposite position} & {\bfseries Median velocity in first group (m/s)} & {\bfseries Opposing velocity} \\
\midrule
42 & On & 44/47 & 0.44 & 219/229 \\
42 & Off & 77/91 & 0.20 & 417/507 \\
43 & On & 36/48 & 0.60 & 189/199 \\
43 & Off & 77/96 & 0.22 & 473/529 \\
\bottomrule
\end{tabular*}
\end{table}

With the ball on the opposite side, the two policies trained without the approach reward moved toward the reference side in 84.6\% and 80.2\% of samples. Following the ball's lateral velocity would also yield this direction. When the ball's velocity pointed the other way, the same policies still moved toward the reference side in 82.2\% and 89.4\% of samples. All four policies moved toward the reference side in a majority of samples in both groups. Following the current ball position alone or always moving with the ball's lateral velocity cannot readily explain both patterns.

\section{Discussion}\label{sec:6}

\subsection{How the Two Rewards Guide Autonomous Striking}\label{sec:6.1}

\textbf{Contact and control of the outgoing ball.} Both scoring schemes in Section~\ref{sec:5.4} led to frequent contact early in training, yet the counts of returns clearing the net and landing in bounds differed sharply. When a qualifying contact earns nearly fixed credit, improving alignment or closing speed earns additional task credit only if the ball eventually lands in bounds. Table~\ref{tab:3} shows how rarely this happened in either window of the run with outcome scoring.

\textbf{Temporal credit assignment.} Contact and landing are typically about a second apart for in-bounds returns. During that interval the robot can already adjust its posture for the next shot. Scoring the outgoing state immediately assigns return quality to the step that determines the outgoing flight, leaving subsequent task outcomes to evaluate recovery actions. Earlier assignment also changes temporal discounting. At the median delay in Section~\ref{sec:5.4}, assigning the same score 108 steps later would give it a weight of $0.995^{108}\approx 0.58$ at contact. This calculation describes the discount applied to a fixed score. Training also bootstraps across rollout boundaries using value estimates. The effect of immediate scoring on learning speed remains to be measured separately.

\textbf{Which movements did the policy learn?} The full method extends feedback to near misses and blocked returns and guides base motion through observation, approach, and recovery rewards. Training leaves the footwork, swing timing, and coordination of legs and arm unspecified for each shot. Both independent runs in the main experiment produced consecutive in-bounds returns with at least 2 m of displacement per stroke. Outcome scoring changes the evaluation of both swing and return quality, so this comparison cannot establish the necessity of either reward.

Graded feedback introduces a trade-off. Under the scoring rule in Section~\ref{sec:4.2}, a return blocked by the net can still earn a high landing score, so reward rankings may differ from actual success rankings. One test would hold reward timing and the clearance term fixed, vary only whether predicted failures to clear the net receive landing credit, and compare actual in-bounds rates. For swing quality, a comparison under the same collision model could separately score minimum distance, position at plane crossing, and crossing position with closing speed. This would help distinguish their effects on retreating swings and tangential misses.

\subsection{Perceptual Representation and the Limits of Autonomous Striking}\label{sec:6.2}

Trajectory prediction can play two distinct roles. As a training target, the future path provides supervision even before the robot makes contact. As an input to control, an explicit forecast determines which information about the ball the downstream policy receives. The full policies sustained rallies after removal of the prediction head, showing that the forecast can serve solely as a training target in this task. End-to-end learning here spans detection histories to joint targets. The front end still provides geometric measurements, confidence scores, and base pose estimates.

The supervision ablation in Section~\ref{sec:5.5} holds the execution architecture fixed. The separate predictor changes both the controller input and the path of control gradients. Allowing control gradients to reach the predictor while keeping its output format fixed would help separate these effects. Table~\ref{tab:5} compares three systems trained with one seed each. The policy using filtered states also differed in supervision and curriculum progression, so the gap in return performance cannot be attributed to filter error alone.

In the POINT study, the authors’ implementation of LATENT achieved a higher in-bounds rate than POINT with ground-truth ball states. Simulated perception reversed the ordering \cite{ref22}. For our planner, restricting when the ball state was available reduced the in-bounds rate on the highest tier from 86.9\% to 39.9\% (Appendix~\ref{sec:C.6}). Large lateral displacements may require the robot to start moving while the ball is still far away and estimates are unreliable. Testing this explanation requires controlling for ball distance and available reaction time.

\subsection{Approach Guidance and the Timing of the Stroke}\label{sec:6.3}

The approach reward led to earlier exposure to the full shot range for seeds 42 and 43. For seed 44 the curricula progressed at similar rates. The remaining rewards and trajectory supervision allowed policies to learn to strike on the move without the approach reward. The direction of the change in overall in-bounds rate varied across seeds. Curriculum progression and the distribution of incoming shots help interpret these differences.

The approach reward guides the base toward the intersection of the incoming path with a reference line behind the baseline. This spatial preference may indirectly affect swing timing. Given the same training budget and matched opening shots with high lateral demand, the policies without the reward reached fewer balls. On shots reached by both policies, they usually made contact earlier, before the ball traveled as deep into the court. Varying the reference line while holding the reward scale fixed would help test whether its location affects contact depth and return success.

The additional replays provide behavioral evidence consistent with anticipatory motion decisions. Before the ball crosses the longitudinal line through the initial base position, the robot can already be moving toward the other side. Together with the opposing-velocity results, this suggests that the direction of lateral motion often agrees with the side on which the ball will arrive. The reference side depends on the trajectory and the initial base position. Actual contact can occur elsewhere. Changing the reference depth changes both sample selection and the resulting proportions (Appendix~\ref{sec:C.4}).

The two groups of shots also differ in ball position and speed. A feedback law that switches directional cues according to ball distance could yield similar behavior. A more direct test would hold the robot state and latest detection frame fixed while varying the preceding observations to indicate shots requiring movement to the left or right. One could then compare actions before the next frame arrives. Even if the actions differ, establishing whether the policy internally simulates multiple future steps would require additional evidence.

\subsection{Scope of Rallying and Requirements for Physical Deployment}\label{sec:6.4}

The rules permit volleys, but every valid return by either policy in the main experiment came after the incoming ball's first bounce. The shots were concentrated near the baseline, so the results primarily support striking on the move in baseline rallies.

Continuous evaluation preserves the robot's motion state from one stroke to the next while also introducing the effects of shot selection. When the robot moves near a sideline, the virtual opponent filters the next shot based on that position. This may exclude shots requiring a rapid reversal across the court. Section~\ref{sec:5.3} shows that the robot can continue returning reachable shots after substantial movement. Characterizing the limits of sustained movement will require examining the effects of recovery time, the magnitude of direction changes, and the interval between strokes.

Our simulation of onboard observations begins with detections and base pose estimates. Physical deployment will require measuring detection rates for near and distant balls, localization error, and end-to-end latency with the robot in motion. Falls and brief excursions beyond motion thresholds already occur in simulation. Hardware evaluation should therefore measure joint loads and continuous operating time alongside return performance.

\section{Conclusion}\label{sec:7}

AutoStriking trains a legged manipulator to rally without external commands for individual strokes. The generalized impact time extends swing evaluation to near misses. The generalized return trajectory lets us score clearance and landing position even for blocked returns. Trajectory supervision and control jointly train the detection encoder, and the deployed policy generates whole-body actions directly from detection features and the robot state.

In closed-loop simulation with position-dependent selection of baseline shots, both policies in the main experiment returned consecutive shots in bounds while moving at least 2 m on each stroke. Early in training, a policy rewarded for binary outcomes made frequent contact but rarely returned the ball in bounds. With the same training budget and execution architecture, trajectory supervision improved both contact and in-bounds rates across the two seeds. The robot also learned to move and strike without the approach reward and tended to make earlier contact on matched opening shots that both policies reached.

\startappendix

\section{Simulated Onboard Observations and Joint Training}\label{sec:A}

\subsection{Detection and Localization Models}\label{sec:A.1}

\textbf{Camera configuration.} Both stereo rigs have a nominal stereo baseline of 60 mm and a per-camera resolution of 1,920 × 1,200. The telephoto and wide-angle rigs have horizontal fields of view of approximately 40° and 83° and upward mounting angles of 4° and 10°, respectively. We sample the ball radius for projection from 31.75–33.35 mm for each incoming shot and use a fixed radius of 32.7 mm for collision detection.

\begin{figure}[!htbp]
\centering
\includegraphics[width=\linewidth]{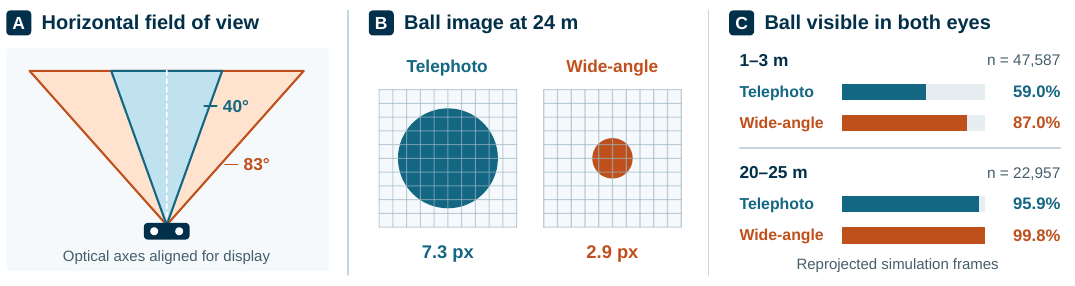}
\caption{\textbf{Image scale and field of view for the two stereo rigs.} A aligns the optical axes to compare horizontal fields of view. B places the same nominal ball 24 m along each optical axis. Each grid cell is one pixel wide. C reprojects identical simulated motions to measure how often the ball center appears in both views of a stereo rig. Blue denotes the telephoto rig and orange the wide-angle rig. A and B are geometric examples. C is an analysis for sensor selection.}\label{fig:A1}
\end{figure}

\textbf{Geometric trade-off.} For a ball of radius 32.7 mm placed 24 m along the respective optical axes, the telephoto and wide-angle rigs yield image diameters of approximately 7.3 and 2.9 pixels and disparities of approximately 6.7 and 2.7 pixels (Figure~\ref{fig:A1}).

\textbf{Offline reprojection.} We fixed the base and ball trajectories recorded under the original camera layout for four earlier policies and reprojected them using the simulation settings above. Each recording covered 256 courts for 30 s. Starting at step 50, we retained samples every 0.05 s during incoming flight and grouped them by the distance from the ball center to the midpoint between the centers of the two stereo rigs. We restricted depth to 0.25–30 m, fixed the ball radius for projection at 32.7 mm, and required an image diameter of at least 2 pixels.

At 1–3 m, the telephoto and wide-angle rigs achieved binocular coverage of 59.0\% (28,060/47,587) and 87.0\% (41,391/47,587), respectively. At 20–25 m, coverage rose to 95.9\% (22,016/22,957) for the telephoto rig and 99.8\% (22,908/22,957) for the wide-angle rig. Most distant balls fell within both fields of view. The telephoto rig provided a larger image and greater disparity. Reprojection did not run a detector and cannot isolate the contribution of either rig to return performance.

\textbf{Main experiment.} Section~\ref{sec:5.3} uses the same depth and image diameter thresholds with exposure frames from the main experiment. After the initial period of invisibility, the ball counts as visible if it is in view of at least one camera of either rig.

Stereo matching requires a vertical offset of at most 12 pixels between detection box centers, a disparity of at least 0.1 pixels, and a box width ratio between 0.4 and 2.5. When several pairings are feasible, we prefer the one with the smallest vertical offset.

The cameras capture a frame every 50 ms. Each episode has a base latency sampled from 80–180 ms, with up to 10 ms of additional jitter per frame. Each incoming ball also has an initial period of invisibility of 0–0.5 s measured at exposure time. The monocular miss probability varies with effective distance and angular speed in the image. Both cameras in a stereo rig can miss the ball simultaneously for one to three consecutive frames. Camera orientation includes a bias sampled at reset and a frame-dependent perturbation. We sample the standard deviation of independent box-center noise from 0.7–1.3 pixels and apply a stereo disparity bias of up to 0.6 pixels in magnitude. Each camera models up to three stationary objects on the ground that can generate false detections. Detection confidence varies with effective distance and includes additive noise. The encoder receives both candidate geometry and confidence.

Pose error comprises a fixed bias sampled at each reset and bounded time-varying drift. Position biases along the two horizontal axes are each sampled within ±0.147 m, height bias within ±0.026 m, and heading bias within ±0.87°. The standard deviation of position drift is 0.017 m horizontally and 0.056 m vertically. Both detection positions and racket states are computed from imperfect measurements. The racket inputs include the racket center position relative to the base, its velocity relative to the court, and the racket normal, all expressed in a horizontal frame aligned with the base.

We sample joint command latency from 4–8 ms. The previous action $a_{t-1}$ in Figure~\ref{fig:2}A is an input to the policy. We model actuation latency separately. We multiply position and velocity gains by factors in the range 0.8–1.2, sample ground sliding friction from 0.6–1.0, vary base mass by \ensuremath{-}2 to 4 kg, and offset joint zero positions by up to ±0.015 rad. Every 3–6 s, the environment applies an external disturbance for 0.15–0.35 s with horizontal force magnitude 0–20 N and vertical force \ensuremath{-}3 to 3 N.

\subsection{Network Architecture and Prediction Loss}\label{sec:A.2}

\textbf{Encoder.} $E_\theta$ projects each frame to a token, adds positional embeddings, and prepends a learned summary token. Two Transformer layers use four attention heads each, 64-dimensional embeddings, and a feedforward width of 128. Projecting the summary output yields 128-dimensional features $f_t$.

\textbf{Policy.} A single-layer gated recurrent unit (GRU) in $\pi_\phi$ updates the 256-dimensional state $h_t$. A multilayer perceptron (MLP) maps $h_t$ to the action mean $\mu_t$ and exploration parameters $z_t^{\mathrm{act}}$. Its hidden layers have 512, 256, and 128 units with ELU activations.

\textbf{Joint targets.} In $q_j^*=q_j^0+s_j a_j$, $q_j^0$ is the reference angle and $s_j$ is 0.125 rad for the hip, 0.25 rad for thigh and calf joints, and 0.5 rad for the arm.

\textbf{Exploration.} A sigmoid maps each component of $z_t^{\mathrm{act}}$ to $(0,1)$ for linear interpolation between the log standard deviation bounds. Before action scaling, standard deviations range from 0.15 to 1.0 for the legs (initially 0.915) and 0.35 to 1.0 for the arm (initially 0.952).

\textbf{Prediction targets.} Time is in seconds from the opponent's stroke. Using the sampled ball parameters, we simulate two bounces at $t_1,t_2$ and the first landing position without racket intervention. From the true state at $t$, we sample ten future positions over the remaining time $\Delta_t=\max(0,t_2-t)$ at

\begin{equation}
t_k^{\mathrm{pred}}=t+\frac{k}{10}\Delta_t,\qquad k=1,\ldots,10.
\end{equation}

The 41 targets comprise current 3D position and velocity, ten future 3D positions, the first 3D landing position, $t_1-t$, and $\Delta_t$. We retain negative $t_1-t$ after the first bounce. Regression requires an incoming ball, two or more delivered frames with true detections, and a known second bounce time.

\textbf{Prediction loss.} The MLP $P_\psi$ has one hidden layer of width 128. For sample $i$ and target $j$ with value $y_{ij}$, we predict mean $\mu_{ij}$ and clip the log variance to $[-10,4]$, giving $s_{ij}$. The variance-weighted regression loss \cite{ref39} is

\begin{equation}
\ell_{ij}=\frac{1}{2}\operatorname{sg}\!\left(e^{\beta s_{ij}}\right)
\left[s_{ij}+(y_{ij}-\mu_{ij})^2 e^{-s_{ij}}\right],\qquad \beta=0.5.
\end{equation}

Here $\operatorname{sg}$ preserves the forward value and stops gradients. With validity label $m_i$, predicted logit $l_i$, and target dimension $d_y=41$, the auxiliary loss is

\begin{equation}
\mathcal L_{\mathrm{aux}}
=\frac{\sum_i m_i\sum_{j=1}^{d_y}\ell_{ij}}
{\max(1,d_y\sum_i m_i)}
+0.1\,\operatorname{BCEWithLogits}(l,m).
\end{equation}

Validity classification uses all samples. Stopping gradients through the variance weight limits the suppression of regression gradients at large predicted variances.

\subsection{Optimization and Curriculum}\label{sec:A.3}

Each rollout spans 48 control steps (0.48 s). For nonterminal segments, we bootstrap from the value estimate at the end of the rollout. We clear recurrent memory when the environment resets. After each rollout, we run five epochs of Adam with eight minibatches per epoch, partitioning by parallel court and preserving temporal order within each court. The initial learning rate is $10^{-4}$, adjusted adaptively according to the KL divergence between the old and new policies with a target of 0.01. The discount factor is 0.995, the generalized advantage estimation parameter is 0.975, and the PPO clipping range is 0.2. The value loss coefficient is 1 and the entropy bonus coefficient is 0.0003. We weight squared first and second temporal differences of the action means by 0.001 and 0.01, respectively, excluding differences across episode boundaries. We separately clip the joint gradient of the policy and prediction head and the gradient of the critic to norm 1.

The critic is a multilayer perceptron with three hidden layers of the same widths as the action head. Its inputs include noise-free proprioception, true base pose and linear velocity, the full ball state, and a second copy of the ball state subject to visibility filtering. The critic thus has access to ball information that the policy may not yet have observed. We use it only for value estimation during training.

The main experiment begins with an upper limit of 0.6 m/s on lateral demand. Difficulty increases once the recent contact rate reaches 0.7, up to a final selection limit of 1.5 m/s. Each scored ball updates the moving average of contact rate with a weight of 0.0001. When the threshold is met, each scored ball raises the upper limit on the preferred mean lateral speed by $5\times10^{-7}$ m/s. Below the threshold, the limit stays fixed. The sampler generates at most 64 candidates per attempt. If no candidate meets the curriculum limit but some satisfy the overall reachability constraint, it selects the reachable candidate with the lowest lateral demand. Once the full range is available, the curriculum increases regularization weights for action changes, joint torques, joint accelerations, limit violations, and collisions based on the recent contact rate.

\section{Ball and Racket Physics, Shot Selection, and Rewards}\label{sec:B}

\subsection{Ball–Racket Interaction}\label{sec:B.1}

We integrate the ball's equations of motion with a fourth-order Runge–Kutta method. Incoming balls have zero initial topspin, wind speed is zero, and spin-induced lift is disabled throughout flight. The airborne velocity satisfies $\dot{\mathbf v}=\mathbf g-\|\mathbf v\|_2\mathbf v/L$. We sample the drag length $L$ from 43.97–57.16 m and the ball mass from 56.7–58.5 g. We sample the nominal coefficient of normal restitution at the ground from 0.72–0.78. Above a normal incident speed of 7 m/s, this coefficient decreases by 0.006 for each additional 1 m/s, down to a minimum of 0.55.

We divide each control step into four intervals for detecting racket plane crossings. We interpolate the ball and racket centers using cubic Hermite interpolation with endpoint positions and velocities, and the racket orientation using shortest-arc quaternion interpolation. We split flight segments at bounces and alternate the Illinois variant of false position with bisection to refine roots in sign-changing intervals. The semimajor and semiminor axes of the string bed are $\ell_a=0.165$ m and $\ell_b=0.125$ m. The condition $\rho\leq 1$ in Section~\ref{sec:4.1} corresponds to racket contact. The model has no frame collision outside the string bed. A crossing outside the racket counts as a miss only if it passes the checks. For simultaneous events during the incoming phase, the second bounce takes priority, followed by racket contact, body contact, and a qualifying crossing outside the racket.

Either racket face can make contact. The coefficient of restitution is 0.85 at the center and decreases quadratically with normalized radius, falling by 35\% at the edge. The friction coefficient is 0.4, and we sample the effective normal mass from 0.18–0.26 kg. Further contact with the racket or robot body before the first landing of a return constitutes a fault. The ball clears the net if its bottom passes above the net or the ball passes outside a net post. A ball landing on a line counts as in bounds.

\subsection{Shot Generation and Reachability Filtering}\label{sec:B.2}

The opening shot originates 10.5–13.0 m from the net, within 3.2 m of the longitudinal centerline, at a height of 0.85–1.30 m. For follow-up shots, we sample a time uniformly from the feasible striking interval along the robot's actual return trajectory after the bounce on the opponent's side. The opponent's striking region extends from the service line to 2.5 m behind the baseline and laterally up to 1.8 m beyond the singles sidelines. Its height range is 0.4–2.0 m. The virtual opponent models shot launches and rally continuation without its own whole-body dynamics.

For each launch position, the simulator samples a target apex after the first bounce of the incoming shot. The target spans the singles court width, from 2 m in front of the robot's baseline to 3 m behind it, at a height of 0.6–1.6 m. The simulator then solves for the launch speed and elevation angle using nominal ball parameters. Candidates must have a launch speed of 10–20 m/s, at least 0.15 m of net clearance, a height no greater than 3.2 m before the first bounce, and a first landing inside the robot's singles court. These targets serve only to generate incoming shots. The policy never receives them as stroke commands.

We compute $v_{\mathrm{req}}$ from Section~\ref{sec:5.1} using the lateral base coordinate at shot selection and require it to be at most 1.5 m/s. To estimate the reference-line intersection and arrival time, we assume uniform horizontal motion in a straight line between bounces, extrapolating horizontally if necessary. We recompute difficulty using the robot's position at launch. Because the robot could move in the interim, 21 of 28,768 shots exceeded 1.5 m/s at launch, with a maximum of 1.565 m/s. We retain all of them in the highest tier.

For each candidate, we estimate the time available for locomotion. We subtract the ball's initial invisible interval and the mean base detection latency (0.13 s) from its time of flight to a candidate location, leaving $\Delta$. For $\Delta>0$, given acceleration $a_{\max}=2$ m/s² and speed $v_{\max}=2$ m/s, the upper bound on horizontal travel from rest, allowing contact while moving, is

\begin{equation}
D_{\max}(\Delta)=
\begin{cases}
\tfrac12 a_{\max}\Delta^2,& \Delta\leq v_{\max}/a_{\max},\\
v_{\max}\Delta-v_{\max}^2/(2a_{\max}),& \Delta>v_{\max}/a_{\max}.
\end{cases}
\end{equation}

We sample 64 instants during the interval after the first bounce when the ball center is 0.5–1.6 m above the court. A candidate passes this check if at any sampled instant the horizontal distance from the ball to the base position at shot selection is at most $D_{\max}(\Delta)+0.72$ m. The additional 0.72 m approximates the racket's reach. The filter assumes a start from rest and immediate acceleration in the correct direction. Actual incoming shots are also subject to randomized dynamics. We use the reachability filter in both training and evaluation. A point ends if the opponent cannot find a feasible striking interval or a qualifying follow-up shot.

\subsection{Reward Parameters, Scoring Checks, and Worked Examples}\label{sec:B.3}

Table~\ref{tab:8} gives the settings for the full method. The position factor and the two components of return quality are dimensionless. Their weights set the reward scales. Removing the approach reward sets only $\lambda_m$ to zero.

\begin{table}[!htbp]
\centering
\caption{\textbf{Task reward and approach parameters for the full method.} The speed cap applies only to swing scoring. The reference line lies 1 m behind the baseline. Progress measures horizontal base motion.}\label{tab:8}
\small\setlength{\tabcolsep}{3pt}\renewcommand{\arraystretch}{1.18}
\begin{tabular*}{\linewidth}{@{}@{\extracolsep{\fill}}llr@{}}
\toprule
{\bfseries Symbol} & {\bfseries Meaning} & {\bfseries Value} \\
\midrule
$\kappa_{\mathrm{in}}$ & Decrease in position factor from center to string-bed edge & 0.5 \\
$\kappa_{\mathrm{out}}$ & Upper bound on the off-racket position factor & 0.3 \\
$\delta_0$ & Radial gap at which the position factor vanishes & 1 m \\
$\bar v_r$ & Cap on the racket's contribution to normal closing speed & 10 m/s \\
$\lambda_s$ & Swing reward scale & 100 \\
$\lambda_h$ & Clearance weight & 50 \\
$\lambda_p$ & Landing weight & 50 \\
$\varepsilon$ & Radius within which further approach earns no credit & 0.7 m \\
$\lambda_m$ & Reward per unit of approach progress & 15 points/m \\
\bottomrule
\end{tabular*}
\end{table}

\textbf{Missed swings (Figure~\ref{fig:3}A–C).} The ball and racket centers move in opposite directions at constant speeds of 15 m/s and 7.5 m/s. Their initial longitudinal and lateral separations are 0.11 m and 0.20 m. The minimum center distance is 20 cm for both orientations. In the face-on case, the minor axis runs laterally. The ball surface reaches the extended plane $(0.11-0.0327)/22.5$ s after the start of the control step, or about 3.44 ms. The radial gap is 7.5 cm, giving a position factor of $c=0.2775$. Rotating the face by 90° about the vertical axis keeps the ball center 0.20 m from the plane throughout. No crossing occurs and the swing scores zero. Neither swing makes physical contact.

\textbf{Crossing checks.} The projected ball center must be within 3.5 m of the racket center. The ball speed and its speed relative to the racket center must both exceed 0.5 m/s, and both velocity vectors must form angles of at least 30° with the racket plane. The normal component of the relative velocity must have the same sign as the change in signed distance over the interval. A crossing outside the string bed must pass all checks. A string-bed contact that fails a check still produces a collision and receives a return evaluation but earns no swing quality reward. The closing-speed weight in Section~\ref{sec:4.1} is $w_v=\operatorname{clip}((v_n+6.33)/28.33,0,1)$, with speeds in m/s.

As the horizontal distance between the ball and the base increases from 0.8 m to 4.8 m, the stance factor decreases linearly from 1 to 0.5. As the horizontal distance between the ball and the arm mount increases from 0.30 m to 0.75 m, the shoulder-distance factor increases linearly from 0.7 to 1. Both factors take the nearest endpoint value outside these intervals. Training gives no preference to a fixed side for striking.

We compute return scores along the generalized return trajectory. The clearance term is zero for a ball that lands before reaching the net plane. At that plane, if the bottom of the ball is at or below the top of the net, the score increases linearly with the ratio of ball-bottom height to net height, up to 0.4. Just above the net, the score starts at 0.55 and increases linearly to 1 at a clearance of 0.3 m. The full-credit landing region extends from the net to the opponent's service line and stays at least 0.4 m inside each singles sideline. Credit tapers to zero at the court boundary. Outside the court, the score decreases by 0.2 per meter of shortest distance to the court, down to \ensuremath{-}1. The two terms are computed separately and combined as a weighted sum. If no landing occurs within the prediction horizon, the landing term takes its minimum value.

\textbf{Return example.} With the bottom of the ball 10 cm below the top of a 0.914 m net at the net plane, the clearance term contributes 17.8 points. An extrapolated landing in the full-credit region adds 50 points. A landing on the baseline adds zero. The net stops both returns, giving the same actual outcome.

During the incoming phase, the viewing reward uses the smaller angular deviation between the ball direction and the two camera axes, with a width of 15° and a maximum of 5 points per second. We grant full credit when the ball is predicted to pass the base in the horizontal plane within 0.18 s to avoid constraining the swing. During other phases, we reward alignment with the direction of the opponent's half, using a width of 20° and a maximum of 2.5 points per second. Both terms decay as $\exp[-(\alpha/\sigma)^2]$, where $\alpha$ denotes angular deviation and $\sigma$ the corresponding width. The recovery reward decreases linearly from 2 points per second at the starting position to zero at distances of 8 m or more. The starting position is 1 m behind the midpoint of the robot's baseline.

The approach reference is valid only while the incoming ball moves toward the robot's baseline and has yet to cross the reference line. We exclude the launch step, the first step after a court reset, and transition steps with no defined reference from progress scoring. We penalize squared excesses in horizontal base speed above 2 m/s and horizontal acceleration above 2 m/s² with per-second coefficients of 200 for speed and 30 for acceleration. Acceleration is computed from velocity after low-pass filtering with a time constant of 0.3 s. A fall incurs a penalty of 150 points and ends the episode.

\section{Evaluation Details and Training Comparisons}\label{sec:C}

\subsection{Launch Window and Counting Consecutive Returns}\label{sec:C.1}

\textbf{Rally length.} On courts with no earlier fall, the first timeout reset occurs at the end of control step 4,512 (45.12 s), leaving 14.88 s before the launch window closes. Across all courts, 2,267 points began with an opening shot at or after 45.12 s. Of these, 776 had exactly four follow-up shots, and none reached five. This group also includes courts with earlier falls.

The interruption flag records only falls and timeouts. We separately checked the outcome and decision time for the last ball of each point. Among rallies with exactly four follow-up shots, 286 for training seed 42 and 422 for seed 43 had their final return confirmed in bounds only after launches stopped. None carried an interruption flag. The available records cannot determine how many of those rallies would have continued with a longer launch window.

\textbf{Consecutive returns.} Within each training seed, evaluation seed, and parallel court, we sort incoming balls by the opponent's launch time and use opening shots to separate points. Let $I_j$ indicate whether the robot returned incoming ball $j$ in bounds, and let $D_j$ denote the net horizontal base displacement from launch to contact. If $I_j=1$, $D_j\geq 2$ m, and incoming ball $j+1$ occurs within the same point, we include this pair of consecutive shots in $\mathcal P$. The conditional in-bounds rate pooled by follow-up shot in Section~\ref{sec:5.3} is

\begin{equation}
\widehat p_{\mathrm{next}}=\frac{1}{|\mathcal P|}
\sum_{(j,j+1)\in\mathcal P} I_{j+1}.
\end{equation}

Within $\mathcal P$, we additionally require $I_{j+1}=1$ and $D_{j+1}\geq 2$ m to identify adjacent in-bounds returns with large displacements on both strokes. The first policy produced 21 such pairs across 21 points and the second produced 68 across 62 points. The four sequences of three qualifying strokes for seed 43 each occurred in a different rally. Displacement on each stroke starts at the opponent's launch and excludes motion between the robot's return and the opponent's next stroke.

In the pooled data, follow-up shots in the highest lateral demand tier and follow-up shots after large displacements each yielded 1,367 in-bounds returns. The first selection uses the current shot's $v_{\mathrm{req}}$ and the second uses the preceding stroke's $D_j$ and outcome. Their intersection contains 118 shots with 95 in-bounds returns. Both groups include launched shots interrupted before resolution. Visibility is pooled over exposure frames. For follow-up shots in the highest lateral demand tier, the counts are 25,572/27,062 frames for seed 42 and 23,906/25,582 for seed 43.

\subsection{Training Comparisons in an Earlier Configuration}\label{sec:C.2}

We separately examined trajectory supervision and approach guidance in an earlier configuration (Table~\ref{tab:9}). Each comparison used its own reference configuration and varied only the training term under study. Each policy was trained from scratch for 10,000 iterations and reevaluated using the same earlier opening-shot pool and three evaluation seeds. The trajectory supervision comparison used training seeds 42 and 43, and the approach guidance comparison used seeds 42, 43, and 44. Earlier evaluations grouped shots by required horizontal acceleration and omitted the position-dependent reachability filter used in the main experiment. The highest tier may include shots beyond our current assumptions about motion capability.

\begin{table}[!htbp]
\centering
\caption{\textbf{Two ablations in earlier training configurations.} Each independently trained policy was reevaluated with three evaluation seeds. Shot counts are totals, and rates are equally weighted means across training seeds ± sample standard deviations. Each comparison concerns retaining or removing the same term within a group. Evaluation conditions differ from those in Tables~\ref{tab:2} and~\ref{tab:6}.}\label{tab:9}
\small\setlength{\tabcolsep}{3pt}\renewcommand{\arraystretch}{1.18}
\begin{tabular*}{\linewidth}{@{}@{\extracolsep{\fill}}llrrrr@{}}
\toprule
{\bfseries Ablation} & {\bfseries Condition} & {\bfseries Training runs} & {\bfseries Shots} & {\bfseries Contact (\%)} & {\bfseries In bounds (\%)} \\
\midrule
Trajectory supervision & On & 2 & 28,930 & 72.4 ± 0.7 & 65.7 ± 1.0 \\
Trajectory supervision & Off & 2 & 32,675 & 16.0 ± 2.4 & 10.8 ± 2.3 \\
Approach guidance & On & 3 & 43,130 & 69.4 ± 4.9 & 62.1 ± 5.5 \\
Approach guidance & Off & 3 & 46,987 & 45.2 ± 4.5 & 39.8 ± 4.7 \\
\bottomrule
\end{tabular*}
\end{table}

\textbf{Trajectory supervision.} Removing trajectory supervision reduced the mean contact rate from 72.4\% to 16.0\%. The two policies without supervision encountered only nearby shots during training. During reevaluation, neither made contact on any of the 7,719 shots across the two highest tiers of the earlier difficulty scale. Neither group used the prediction head during evaluation, indicating that the difference arose during training.

\textbf{Approach guidance.} Removing approach guidance reduced the mean in-bounds rate from 62.1\% to 39.8\%. Contact rates fell from 91.3\% to 84.6\% in the lowest tier and from 11.2\% to 1.1\% in the highest. Policies without approach guidance could still return some shots, but none of the three runs progressed through the full prescribed curriculum.

\subsection{Approach Reward Comparison in the Main Configuration}\label{sec:C.3}

\textbf{Curriculum progression.} The curriculum raises shot difficulty based on an exponential moving average of the contact rate, logged every 10 iterations. For training seeds 42 and 43, the first recorded values of at least 0.7 occurred at iterations 1,150 and 900 with the approach reward and at iterations 4,890 and 5,100 without it. The upper limit on required lateral speed increased from 0.6 m/s to 1.5 m/s by approximately iterations 4,650 and 4,360 with the reward. Without it, the limit for seed 42 was 1.46 m/s at iteration 10,000 and first reached 1.5 m/s at the logged iteration 10,150. Seed 43 reached 1.5 m/s around iteration 9,480. Curriculum progression also determines when regularizers such as joint torque penalties take effect. Penalties for excess base speed and acceleration apply from the start of training.

Without the reward, by iteration 10,000, seed 42 had yet to unlock the full range, and seed 43 had trained over the full range for only about 520 iterations. The fixed-budget difference thus includes the effects of altered curriculum progression.

The prespecified criterion required reaching the full curriculum and approaching the full policy’s performance on the highest tier and on follow-up shots after large displacements. It specified no numerical tolerance. For seed 44, the curriculum reached the full range at iterations 4,260 and 4,200 with and without the reward.

\textbf{Distance groups.} We grouped shots by the lateral distance $d_{\mathrm{lat}}$ defined in Section~\ref{sec:5.1}. Distance intervals are 0.5 m wide, including the lower bound and excluding the upper bound. The last interval covers 3 m and above. Within each interval, we measure net horizontal base displacement $D$ from the opponent's stroke to contact. After 10,000 iterations without the approach reward, the policies trained with seeds 42 and 43 returned 1,314/3,237 and 1,761/3,476 shots in bounds in the nearest group and 97/270 and 77/296 in the farthest group. Denominators include all launched shots in each interval. Median displacements use only in-bounds returns.

The two policies made 348 and 107 in-bounds returns with at least 2 m of net horizontal base displacement. For $d_{\mathrm{lat}}<0.5$ m, median net horizontal base displacements were 0.31 m and 0.51 m. For $d_{\mathrm{lat}}\geq 3$ m, the medians were 1.72 m and 1.80 m.

\textbf{Conditional in-bounds rates in Table~\ref{tab:6}.} At 10,000 iterations, among all launched shots with $v_{\mathrm{req}}>1.2$ m/s, the full policies returned 1,096/1,322 and 920/1,174 in bounds, compared with 444/998 and 371/1,035 without the approach reward. For follow-up shots after successful returns with large displacements, selected as in Appendix~\ref{sec:C.1}, the counts were 376/469 and 991/1,126 for the full policies and 194/323 and 56/99 without the reward. All four runs used the same evaluation duration. Removing the approach reward increased the number of falls from 61 to 228 for the first seed and from 24 to 114 for the second.

\textbf{Replication with seed 44.} At 10,000 iterations, the full policy and the policy without the approach reward returned 11,893/14,029 and 14,222/16,014 incoming shots in bounds. The counts were 1,093/1,342 and 508/646 in the highest tier and 1,429/1,643 and 1,170/1,265 on follow-up shots after large displacements. Opening shots accounted for 570/1,781 and 1,205/1,293 successful returns with large displacements. The policies fell 14 and 47 times.

With seed 44, the policies with and without the approach reward produced 184 and 17 pairs of consecutive in-bounds returns with at least 2 m of displacement on each stroke.

\textbf{Extended training.} At 20,000 iterations, the two policies without the approach reward returned 12,234/15,737 and 12,710/15,774 incoming shots in bounds, including 521/735 and 432/620 in the highest lateral demand tier. After a successful return with a large displacement, the corresponding counts on the next shot were 935/1,093 and 877/1,074. We recorded 67 and 46 falls. Of the 1,122 and 1,093 successful returns with large displacements, 1,106 and 1,048 occurred on opening shots. The corresponding counts for the full policies at 10,000 iterations were 208/494 and 408/1,209.

The extended full run for seed 42 produced 12,483/14,580 in-bounds returns, including 1,129/1,286 in the highest tier and 407/460 on follow-up shots after large displacements. We recorded 38 falls. The extended runs without the reward produced 3 and 6 consecutive qualifying pairs for seeds 42 and 43. Only seed 42 has a matched comparison at 20,000 iterations.

\textbf{Matching initial shots.} We selected the first launch on each court for each evaluation seed. We matched the two full policies and the four checkpoints without the reward by evaluation seed, court, ball pool index, and launch step. Table~\ref{tab:10} requires a shot to fall in the highest lateral demand tier in all six records. The 110 qualifying shots correspond to 85 distinct pool indices. Matching the incoming ball does not ensure identical base motion at launch. Within each training seed, we computed paired differences in elapsed time from launch to actual contact and in net horizontal base displacement. Off-racket crossings do not count as contacts.

\begin{table}[!htbp]
\centering
\caption{\textbf{Striking behavior on matched opening shots in the highest lateral demand tier.} The full policy trained for 10,000 iterations. Contact counts are out of 110 shots. On shots reached by both policies, “Earlier” gives the fraction on which the policy without the reward made contact first. We report median paired differences. Positive values indicate earlier contact or greater displacement without the reward.}\label{tab:10}
\small\setlength{\tabcolsep}{3pt}\renewcommand{\arraystretch}{1.18}
\begin{tabular*}{\linewidth}{@{}@{\extracolsep{\fill}}lrrrrrr@{}}
\toprule
{\bfseries Seed} & {\bfseries Iterations without} & {\bfseries Hits with} & {\bfseries Hits without} & {\bfseries Earlier} & {\bfseries Advance (s)} & {\bfseries Change in D (m)} \\
\midrule
42 & 10,000 & 106 & 48 & 46/47 & 0.124 & +0.243 \\
43 & 10,000 & 89 & 50 & 44/44 & 0.079 & \ensuremath{-}0.042 \\
42 & 20,000 & 106 & 71 & 69/69 & 0.268 & +0.762 \\
43 & 20,000 & 89 & 73 & 57/57 & 0.267 & +0.602 \\
\bottomrule
\end{tabular*}
\end{table}

Of these 110 shots, the full policies returned 90 and 75 in bounds. The policies without the reward returned 36 and 33 in bounds at 10,000 iterations and 62 and 59 at 20,000 iterations. Restricting the comparison further to shots returned in bounds by both policies, the policies without the reward made contact earlier in 31/31 and 23/23 pairs at equal budgets. Median advances were 0.116 s and 0.084 s. For the extended runs against the full policies, the counts were 54/54 and 38/38 pairs, with median advances of 0.267 s and 0.269 s. We retained these 110 shots for seed 44 without reselecting them based on its stance. Of these, 108 also fell in the highest tier under both additional policies. The full policy made contact on 91 of the 110 shots and the policy without the reward on 79. These pairs describe behavior on selected shots and do not add independent training runs.

For seed 44, the policy without the reward made earlier contact on all 69 shots reached by both policies, with a median advance of 0.347 s.

\textbf{Sensitivity to shot selection.} We repeated the comparison at 10,000 iterations across all 768 matched opening shots. Among those reached by both policies, the policy without the reward made contact earlier on 491/494, 427/463, and 645/645 shots for seeds 42, 43, and 44. The tendency toward earlier contact thus persisted across the full range of lateral demand.

\subsection{Directional Groups in the Replays}\label{sec:C.4}

We fix the reference position at the horizontal base coordinates $(x_0,y_0)$ at the end of the opening shot's launch step. Let $(x_1,y_1)$ and $(x_2,y_2)$ be the nominal first and second landing positions in the opening-shot pool. Extending the line through these points to depth $x$ gives the lateral coordinate

\begin{equation}
y(x)=y_1+(y_2-y_1)\frac{x-x_1}{x_2-x_1},\qquad s=\operatorname{sign}\!\left(y(x_0)-y_0\right).
\end{equation}

The sign $s$ defines the reference side in Section~\ref{sec:5.7}. We compute it only for replay analysis. The policy never receives nominal landing positions from the opening-shot pool. We observe the system at the end of the 90th step after the launch step. Let $y_b$ be the lateral coordinate of the ball and $v_{b,y}$ and $v_y$ the lateral velocities of the ball and base, respectively. We retain only uninterrupted opening shots still in the incoming phase at that instant, with a nominal time to first bounce exceeding 0.91 s and a longitudinal speed toward the robot's side above 2 m/s. We require $|y(x_0)-y_0|\geq 0.8$ m to exclude trajectories that pass too close to the initial position.

The opposite-position group requires $s(y_b-y_0)\leq -0.3$ m. All samples in this group satisfy $s v_{b,y}>0$. The opposing-velocity group requires $s(y_b-y_0)\geq 0.3$ m and $s v_{b,y}<0$. In both groups, $s v_y>0$ contributes to the numerator, with zero velocities retained in the denominator. For the same shots in the opposite-position group, the full policies were already moving toward the reference side at the end of the launch step in 21/47 and 19/48 cases. The corresponding counts without the approach reward were 47/91 and 46/96. Table~\ref{tab:7} measures velocity direction at a given instant and does not estimate when movement began.

\textbf{Sensitivity to reference position.} The grouping time and thresholds serve an exploratory analysis. If we replace the trajectory coordinate at $x_0$ with $y_\ell$ at the common reference line in Section~\ref{sec:5.1}, then recompute the reference side and select samples again, the fractions moving toward the reference side in the opposite-position group are 61/68 and 43/59 for the full policies and 117/192 and 150/209 without the approach reward. A majority of samples favor the corresponding reference side under both definitions. The change from 77/91 to 117/192 for seed 42 without the reward illustrates sensitivity to the choice of reference depth.

\subsection{Training Logs and Comparisons of Ball Information}\label{sec:C.5}

\textbf{Reporting windows.} We log events every 10 iterations. Table~\ref{tab:3} sums contacts, net clearances, in-bounds returns, and resolved incoming phases within each window. Rates exclude shots interrupted by a fall or timeout before the incoming phase ends. The two windows for seed 42 span a common demand cap and a later period of diverging curricula. Outcome scoring retains the crossing checks. Qualifying contacts receive 100 position points, a closing-speed factor near 1, and no stance or shoulder discount. An actual in-bounds landing earns 100 points on the landing step. All other returns earn zero, regardless of predicted clearance or landing position.

\textbf{Trajectory supervision and policy inputs.} The three conditions in Table~\ref{tab:11} use the same curriculum rules and rewards. Removing supervision sets the prediction loss weight to zero. The separate predictor has the same architecture as the detection encoder and prediction head in the full method. It transforms predicted position and velocity means from court coordinates to the current horizontal base frame. We divide positions, velocities, and times by 5 m, 10 m/s, and 1 s, respectively. Log variances are clipped to $[-10,4]$ and divided by 5. The scaled means and log variances are multiplied by the validity probability, which is also appended to the input. The controller thus receives 41 means, 41 log variances, and 1 validity probability, with no direct access to intermediate encoder features.

\begin{table}[!htbp]
\centering
\caption{\textbf{Early training with different sources of ball information.} We pool events over iterations 1,101–1,200. The trajectory loss is the arithmetic mean of the regression term in Appendix~\ref{sec:A.2} over ten log entries, excluding validity classification. A dash indicates that the loss was not computed. The last column gives the upper limit on lateral demand at the end of the window.}\label{tab:11}
\small\setlength{\tabcolsep}{3pt}\renewcommand{\arraystretch}{1.18}
\begin{tabular*}{\linewidth}{@{}@{\extracolsep{\fill}}lrrrrrr@{}}
\toprule
{\bfseries Condition} & {\bfseries Seed} & {\bfseries Resolved} & {\bfseries Contacts} & {\bfseries Contact rate} & {\bfseries Trajectory loss} & {\bfseries Limit (m/s)} \\
\midrule
Full & 42 & 51,106 & 36,086 & 70.61\% & \ensuremath{-}0.1164 & 0.613 \\
No supervision & 42 & 57,930 & 17,673 & 30.51\% & — & 0.600 \\
Separate predictor & 42 & 54,653 & 21,908 & 40.09\% & \ensuremath{-}0.1253 & 0.600 \\
Full & 43 & 49,592 & 36,664 & 73.93\% & \ensuremath{-}0.1208 & 0.670 \\
No supervision & 43 & 54,469 & 25,268 & 46.39\% & — & 0.600 \\
Separate predictor & 43 & 54,171 & 21,128 & 39.00\% & \ensuremath{-}0.1248 & 0.600 \\
\bottomrule
\end{tabular*}
\end{table}

\textbf{Curriculum progression.} Without trajectory supervision, the moving average of contact rate first reached 0.7 in the logs at iterations 8,300 and 5,750 for seeds 42 and 43. Appendix~\ref{sec:C.3} gives the corresponding iterations for the full method.

\subsection{Ball State Error and Planner Sensitivity}\label{sec:C.6}

Both diagnostics use evaluation seed 11 in separate runs excluded from Table~\ref{tab:5}.

\textbf{Short-term extrapolation from matched detections.} The full policy trained with seed 43 controlled the robot. We ran its auxiliary head for logging only. We propagated the current position and velocity estimates from the filter and the head for 0.3 s under identical nominal dynamics. For the reference, we advanced the true ball state in the simulator over the same interval and expressed the resulting position in the court frame associated with the estimated base pose to remove base localization error. We measured Euclidean position error.

We selected incoming steps more than 0.6 s after launch with the ball more than 1 m from the base, a valid prediction from the head, and finite errors for both estimates. The filter had a lock on 436,473 of 497,069 eligible steps. The head had lower error on 91\% of the locked steps. After at least 0.5 s of continuous lock, median errors over 237,636 steps were 0.59 m for the filter and 0.17 m for the head. On the subset of 11,486 steps with the ball at least 9 m but less than 12 m away, the medians were 2.54 m and 0.37 m. Adjacent steps for the same shot are correlated.

\textbf{Varying planner inputs with the policy fixed.} The planner in Table~\ref{tab:5} updates after receiving two consecutive frames with geometric visibility in the same flight segment. It uses the simulator state at the second exposure and extrapolates between frames under nominal dynamics. The policy trained with seed 42 on this input returned 3,624 of 4,563 shots in bounds (79.4\%). We then required filter lock for state availability and set the latest-frame flag only when both sources set it. The same policy returned 2,696 of 4,594 shots in bounds (58.7\%). The in-bounds rate fell from 73.9\% to 59.7\% on the lowest tier and from 86.9\% to 39.9\% on the highest.

Under these availability constraints, we perturbed continuous inputs as $x_\alpha=x_{\mathrm{ref}}+\alpha(x_{\mathrm{filter}}-x_{\mathrm{ref}})$. For $\alpha$ of 0.25, 0.5, and 1, in-bounds rates fell to 25.5\%, 12.3\%, and 3.8\%. For $\alpha\geq 0.5$, the filter also supplied the bounce flag. Actions can change subsequent incoming shots across closed-loop runs. This test measures sensitivity to degraded inputs for a policy trained on accurate states. The filtered-state policy in Table~\ref{tab:5} used filtered inputs throughout training.

\clearpage
\pdfbookmark[1]{References}{bibliography}
\end{document}